%% file: main.tex
\documentclass[letterpaper]{article} 
\usepackage[ccby]{aaai2027}  
\usepackage[hyphens]{url}  
\usepackage{graphicx} 
\usepackage{natbib}  
\usepackage{caption} 
\usepackage{amsmath}
\usepackage{amssymb}
\usepackage{booktabs}
\usepackage{multirow}

\newcommand{\method}{ReGaze}

\title{ReGaze: Reusable Gaze Memory for\\Hypothesis-Evidence Dual-Query Radiology Report Generation}

\author{
Tao Yang\textsuperscript{\rm 1}\equalcontrib,
Linchao He\textsuperscript{\rm 1,\rm 2}\equalcontrib,
Jingjing Wei\textsuperscript{\rm 3},
Nan Zhou\textsuperscript{\rm 1},\\
Zhenghao Li\textsuperscript{\rm 6},
Yulong Ji\textsuperscript{\rm 4},
Yi Zhang\textsuperscript{\rm 5},
Hu Chen\textsuperscript{\rm 1}\corresponding
}
\affiliations{
\textsuperscript{\rm 1}College of Computer Science\quad
\textsuperscript{\rm 2}National Key Laboratory of Fundamental Science on Synthetic Vision\\
\textsuperscript{\rm 3}College of Electronics and Information Engineering\quad
\textsuperscript{\rm 4}School of Aeronautics and Astronautics\quad
\textsuperscript{\rm 6}Independent Researcher\\
\textsuperscript{\rm 5}School of Cyber Science and Engineering\quad
\textsuperscript{\rm 1--5}Sichuan University, Chengdu, China\qquad huchen@scu.edu.cn
}

\begin{document}
  
\maketitle              
\begin{abstract}
Radiologists' gaze links diagnostically relevant image regions to the clinical concepts considered during interpretation. However, existing gaze-guided methods mainly treat eye tracking as sample-specific supervision or input, restricting its benefit to the few studies with gaze annotations. We propose \method{}, a radiology report generation framework that converts sparse gaze-transcript alignments into a reusable, spatially indexed semantic memory. For a new radiograph, visual patches retrieve clinical semantics only from spatially compatible memory regions, transferring gaze-derived expertise across studies. A hypothesis-evidence dual-query reasoner then separates plausible findings suggested by clinical context and disease-conditioned gaze semantics from patient-specific evidence in the current and optional prior images, before reconciling them through source-aware fusion. At inference, the current radiograph is the only required sample-specific input; clinical context, prior images, and scanpaths are optional. \method{} achieves state-of-the-art performance on MIMIC-CXR, improving over the strongest prior method by $8.2\%$ in CE recall and $5.3\%$ in CE F1. In zero-shot evaluation on the external IU X-Ray test set, it improves CE recall and GREEN over the strongest prior methods by $6.1\%$ and $8.9\%$, respectively. These results demonstrate that sparse gaze annotations can provide reusable knowledge for image-only report generation.

\end{abstract}
\section{Introduction}

Radiology report generation (RRG) requires models to detect subtle abnormalities, associate them with clinically meaningful anatomy, and report only findings supported by the available evidence \cite{wu2025disease,jing2019show}. Radiologists' gaze provides a direct behavioral signal for this process by revealing which regions experts examine while considering particular clinical concepts. Because eye tracking is available for only a small fraction of radiographs, existing gaze-guided methods use it as study-specific supervision or input, or predict a study-specific scanpath \cite{peng2024eye,konwer2026gaze2report}, limiting reuse across unannotated studies.

We ask: \emph{can sparse gaze observations be converted into reusable knowledge?} Synchronized gaze and dictation align an attended region with its verbalized clinical concept, while the broadly regular chest anatomy makes normalized regions a practical index for transfer across studies. However, a concept retrieved from a similar location indicates only a plausible finding, not patient-specific evidence. Directly injecting it may introduce unsupported content, whereas relying only on the image may miss subtle abnormalities. Retrieved gaze semantics should therefore propose \emph{what to examine}, while the patient's images determine \emph{what can be reported}.

\begin{figure}[t]
    \centering
    \includegraphics[width=\columnwidth]{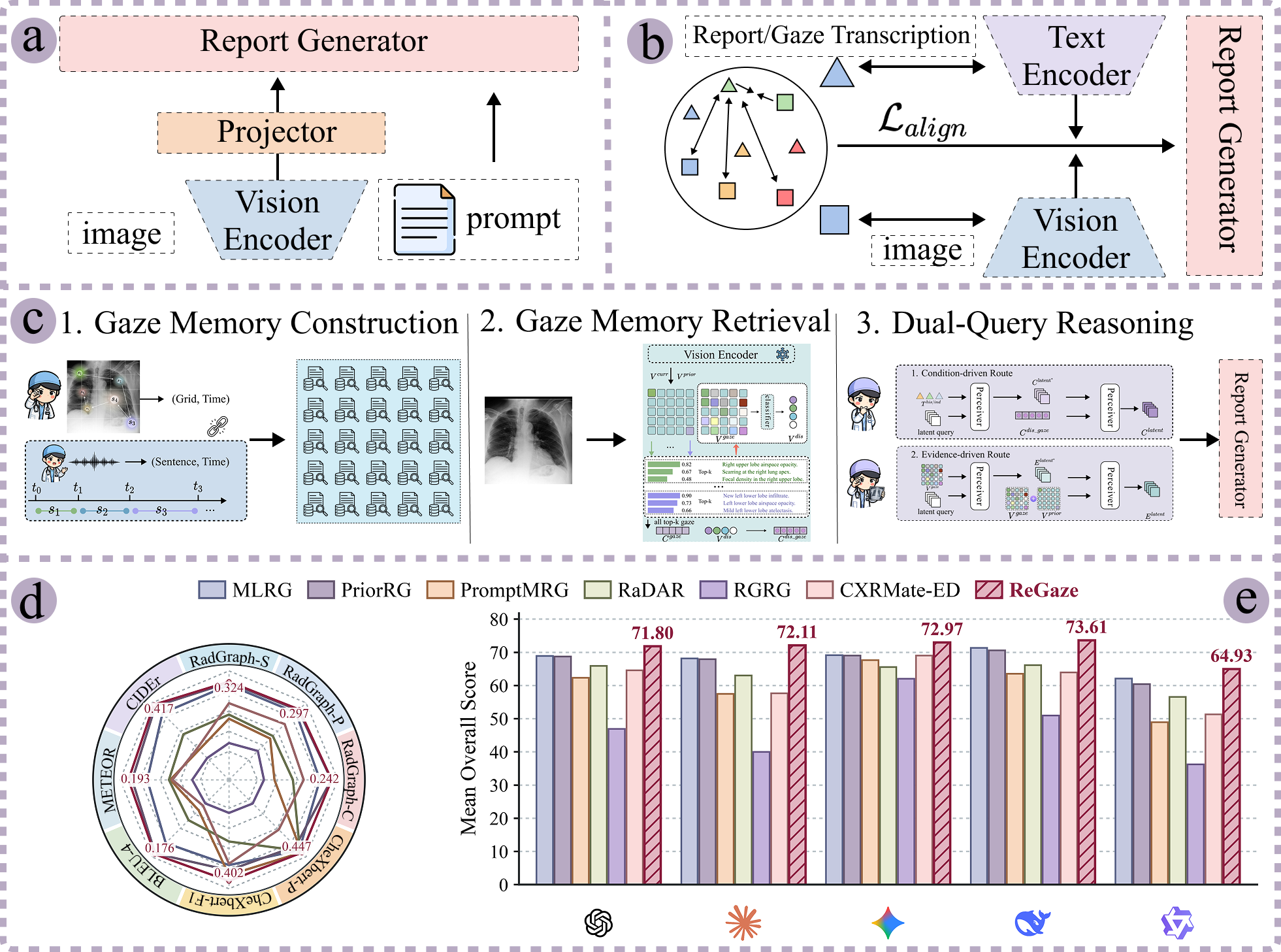}
    \caption{Motivation and overview. (a) Encoder-decoder RRG. (b) Contrastive RRG. (c) \method{} transfers reusable gaze memory through hypothesis-evidence dual-query reasoning. (d) Automatic RRG metrics. (e) Mean clinical scores from five blind LLM evaluators.}
    \label{fig:teaser}
\end{figure}

\begin{figure*}[t]
    \centering
    \includegraphics[width=\linewidth]{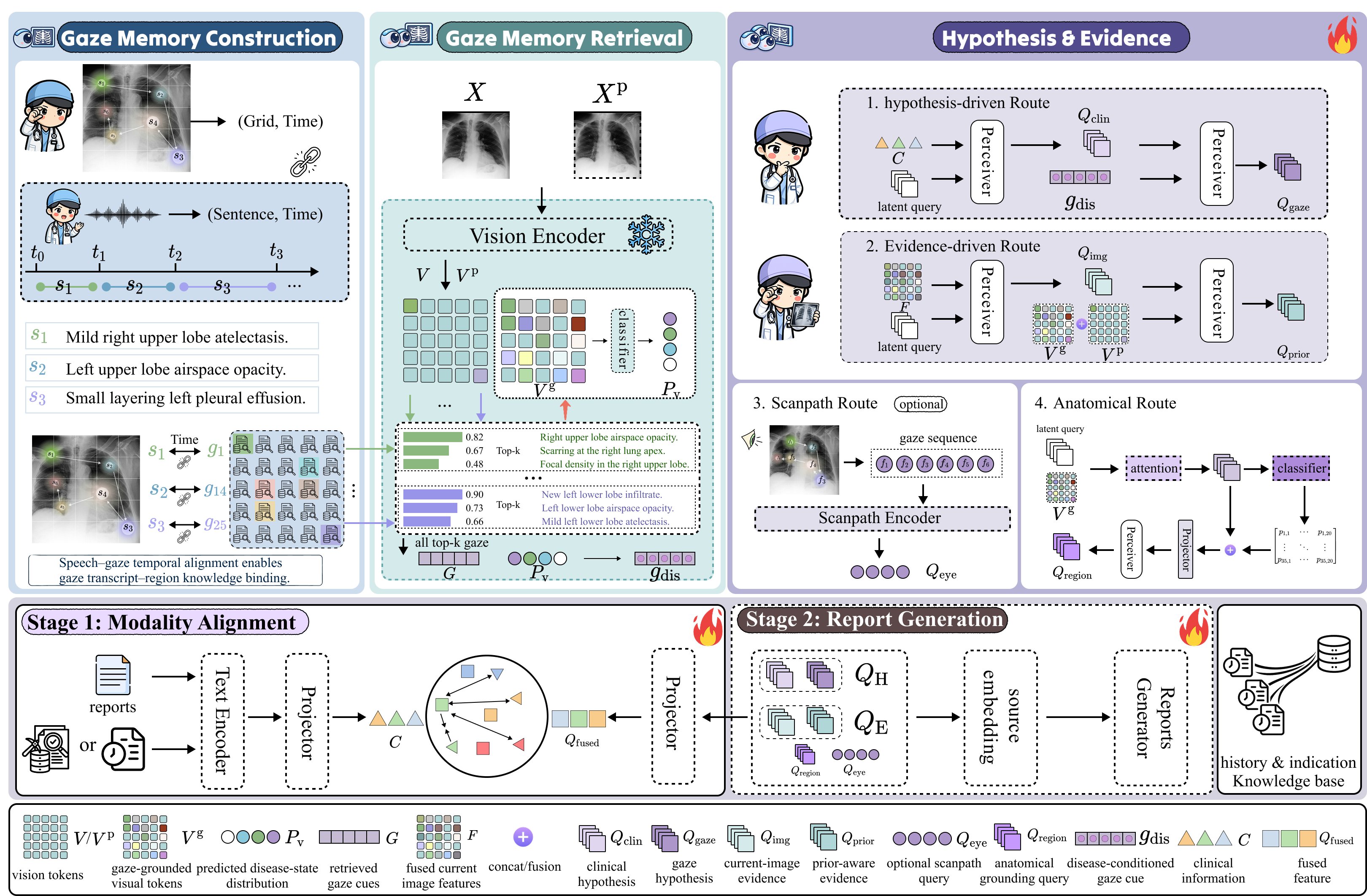}
    \caption{Overview of \method{}. A spatial gaze-transcript memory supplies disease-conditioned hypothesis cues, which are reconciled with patient-specific evidence from the current and optional prior images before report decoding.}
    \label{fig:framework}
\end{figure*}
We propose \method{}, which converts training-set gaze-dictation alignments into a reusable spatial-semantic memory and performs hypothesis-evidence dual-query reasoning, as shown in Fig.~\ref{fig:framework}. For a new radiograph, visual patches retrieve clinical semantics only from spatially compatible memory regions. Disease-conditioned memory cues and available clinical context form the hypothesis-driven query family, representing plausible findings. In parallel, the evidence-driven family represents patient-specific support from the current and optional prior images. Source-aware fusion reconciles the two families while retaining their provenance, reducing the risk that retrieved priors are treated as direct evidence. In essence, gaze memory suggests \emph{where to look}, whereas image evidence determines \emph{what to report}.

The current radiograph is the only required input; available scanpaths refine evidence, while anatomical region-attribute annotations provide training-only grounding supervision. Experiments on MIMIC-CXR, Longitudinal-MIMIC, MIMIC-ABN, and IU X-Ray demonstrate consistent improvements in clinical report quality. Controlled spatial-shuffling, memory-removal, disease-conditioning, and scanpath input interventions further show that the gains depend on spatially matched gaze-language correspondences and that the generator functionally uses the retrieved memory.

The main contributions are:
\begin{itemize}
\item We reformulate gaze-guided RRG from study-specific gaze consumption or prediction into dataset-level knowledge transfer through a reusable spatial-semantic memory constructed from sparse gaze-dictation alignments.
\item We introduce a hypothesis-evidence dual-query reasoner that separates gaze-derived clinical hypotheses from patient-specific image evidence and reconciles them through source-aware fusion.
\item We demonstrate consistent improvements across four datasets and provide controlled evidence for the importance and functional use of spatially aligned gaze memory.
\end{itemize}
\section{Related Work}

\subsection{Radiology Report Generation}

Radiology report generation (RRG) requires models to recognize abnormalities, localize them to clinically meaningful regions, and express the supported findings in coherent reports. Most existing approaches follow an encoder-decoder architecture, combining visual representations learned through Vision Transformers \cite{wang2023metransformer,liu2024context}, contrastive or self-supervised learning \cite{thawakar2024xraygpt,perez2025exploring,nechaev2025chexfract}, or state-space models \cite{hou2025rrg,wang2025cxpmrg} with task-specific Transformers or large language models (LLMs) \cite{zhou2024divide,li2023llava}.

To improve clinical accuracy, several methods inject structured diagnostic knowledge into report generation. Multi-task approaches jointly optimize disease classification and text generation \cite{wang2022automated,yan2022clinical}; PromptMRG, for example, constructs disease-aware prompts from predicted clinical states \cite{jin2024promptmrg}. Region-based methods instead follow a ``localize-then-describe'' paradigm. Tanida \emph{et al.} detect anatomical regions and generate region-specific sentences \cite{tanida2023interactive}, while uMedGround uses multimodal LLMs to associate diagnostic phrases with bounding boxes and models localization uncertainty through multiple hypotheses \cite{zou2025uncertainty}. These approaches improve clinical organization and grounding, but their regions are typically obtained from anatomical detectors, predefined structures, or weak image-text correspondences rather than radiologists' actual reading behavior.

Another line of work retrieves supplementary information, including historical images and reports \cite{liu2025enhanced,liu2026priorrg} and external medical knowledge \cite{sun2025fact,park2025dart,zhou2025learnable}. Such retrieval provides patient history or general clinical knowledge, but does not preserve the spatial correspondence between regions examined by radiologists and concepts verbalized during interpretation.

\subsection{Gaze-based Medical Image Analysis}

Radiologists' gaze reveals both where experts seek diagnostic evidence and how their attention evolves during image interpretation \cite{krupinski2010current,wang2022follow}. Accordingly, eye tracking has been used to improve representation learning, localization, and interpretability in medical imaging \cite{wang2024gazegnn,kim-etal-2025-look,kim2024enhancing}. Early methods mainly treat gaze heatmaps or fixation points as auxiliary supervision. Ma \emph{et al.} align model attention with radiologists' gaze distributions for vision-language contrastive learning \cite{ma2024eye}, while EG-ViT uses fixation-derived masks to suppress diagnostically irrelevant image patches \cite{ma2023eye}. Although effective, these approaches rely on study-specific gaze annotations, whose acquisition is expensive and difficult to scale.

Recent studies have incorporated gaze directly into RRG. EGGCA-Net represents radiologists' attention as Eye Gaze Regions and introduces fine-grained and multi-task branches to align gaze-related visual content with report sentences and disease categories \cite{peng2024eye}. To alleviate the need for observed gaze at inference, other methods predict or simulate gaze from the input image \cite{pham2024fg}. Gaze2Report predicts an image-specific scanpath, aggregates fixation durations into patch-level gaze embeddings, and fuses them with visual features to construct a multimodal prompt for an LLM \cite{konwer2026gaze2report}. Scanpath prediction enables gaze-guided generation without eye tracking at test time, but the resulting guidance remains tied to a newly predicted attention pattern for each input.

Unlike these methods, \method{} neither requires paired gaze for a test study nor predicts a new scanpath for its core reasoning pathway. It converts real gaze-dictation alignments from the training set into a reusable spatial-semantic memory and retrieves location-compatible clinical cues for new radiographs. Because retrieved concepts indicate plausible findings rather than patient-specific support, the proposed hypothesis-evidence dual-query reasoner keeps them distinct from evidence extracted from the current and optional prior images before source-aware fusion. Instance-level scanpaths remain optional when available.

\section{Method}
\label{sec:method}

\subsection{Problem Formulation and Architecture}

Given a current radiograph $X$, \method{} generates a report $Y$. An optional prior image $X^p$ and available clinical context $C$ may provide longitudinal or patient-specific context, but neither is required. As shown in Fig.~\ref{fig:framework}, \method{} follows one core reasoning path: it converts sparse gaze-dictation pairs into a frozen spatial memory, retrieves location-compatible semantics for a new image, uses these semantics to form disease-conditioned hypotheses, and reconciles them with patient-specific image evidence before report decoding.

A frozen vision encoder produces global and patch-level representations of $X$ and, when available, $X^p$. Observed history and examination-indication fields form $C$ and are always retained. Missing fields may be completed by an auxiliary context-imputation module whose retrieval pool contains only MIMIC-CXR training records; this module is separate from the proposed gaze memory, and its leakage controls are documented in the supplementary material.

\subsection{Reusable Region-Level Gaze Memory}
\label{subsec:gaze_memory}

Common report datasets provide study-level text but no explicit correspondence between individual sentences and image regions. We use synchronized gaze and dictation as an intermediate alignment signal. For an image of width $W$ and height $H$, fixation coordinates are normalized as $(x_i/W,y_i/H)$ and assigned to one of $R\times R$ cells. After removing isolated points, nearby fixations are clustered into attended regions. A cluster $c$ with spatial cell $\operatorname{cell}(c)$ and temporal midpoint $\tau_c$ is aligned with sentence $s_j$ when $\tau_c$ falls within its dictation interval $[t_j^s,t_j^e]$. After within-cell deduplication, the resulting semantic sub-memory is
\begin{equation}
\mathcal M_g=
\left\{
\operatorname{norm}\!\left(\Phi(s_j)_{\mathrm{cls}}\right)
\;\middle|\;
\exists c:\operatorname{cell}(c)=g,\ 
\tau_c\in[t_j^s,t_j^e]
\right\},
\label{eq:gaze_memory}
\end{equation}
where $\Phi$ is a chest X-ray language encoder. Equation~\ref{eq:gaze_memory} retains both the clinical meaning of the dictated sentence and the region attended when it was spoken. All entries are constructed exclusively from gaze-transcript pairs in the MIMIC-CXR training split. Validation and test gaze or transcripts are never inserted into the memory, which is frozen before model selection and evaluation.

For visual patch $v_i$ in cell $g(i)$, retrieval is restricted to the corresponding sub-memory:
\begin{equation}
\begin{aligned}
q_i &= W_{\mathrm{mem}}v_i,\qquad
\mathcal I_i=\operatorname{TopK}_{e\in\mathcal M_{g(i)}}q_i^\top e,\\
k_i &= \sum_{e\in\mathcal I_i}\alpha_{i,e}e,\qquad
\alpha_{i,e}=\operatorname{softmax}_{e\in\mathcal I_i}(q_i^\top e).
\end{aligned}
\label{eq:spatial_retrieval}
\end{equation}
Collecting the retrieved cues gives $G=\{k_i\}_i$. Cross-attention also injects each cue into its corresponding image patch, yielding gaze-grounded visual tokens $V^g$. Thus, $G$ proposes location-compatible clinical hypotheses, while $V^g$ carries the same memory into the image stream. The restriction in Eq.~\ref{eq:spatial_retrieval} prevents semantics associated with one part of the chest from being indiscriminately retrieved for a distant region.

\subsection{Hypothesis-Evidence Dual-Query Reasoning}
\label{subsec:dual_query}

The same retrieved sentence can support one diagnostic hypothesis and distract from another. A classifier therefore maps the visual CLS token to $P_v\in\mathbb R^{N_d\times N_s}$, covering $N_d=18$ findings and $N_s=4$ label states. We project this distribution into a disease hypothesis and use it to select relevant gaze-memory cues:
\begin{equation}
\begin{aligned}
h_{dis}&=\operatorname{MLP}\!\left(\operatorname{vec}(P_v)\right),\\
g_{dis}&=\operatorname{Attn}(h_{dis},G,G).
\end{aligned}
\label{eq:disease_conditioning}
\end{equation}
Here, $g_{dis}$ is a disease-conditioned gaze cue: because it is retrieved from training studies, it proposes what may be relevant but does not by itself establish a finding in the current patient.

We next organize the sources into two semantically distinct families. The \emph{hypothesis-driven family} represents plausible finding candidates suggested by clinical context and retrieved expert semantics. The \emph{evidence-driven family} represents patient-specific support from the current and optional prior images. Let $F$ denote fused multi-layer features computed from the current-image encoder states in parallel with, and without injection from, the gaze-memory route that produces $V^g$. The prior-aware feature stream $F^p$ temporally fuses $V^g$ with encoded prior tokens $V^p$ when a prior is available; otherwise, it falls back to the gaze-grounded current stream $\operatorname{LN}(V^g)$. The two families are
\begin{equation}
\begin{aligned}
\mathcal Q_H&=
\left\{
Q_{\mathrm{clin}}=\operatorname{Perc}_{c}(C),\
Q_{gaze}=\operatorname{Perc}_{c}(g_{dis};Q_{\mathrm{clin}})
\right\},\\
\mathcal Q_E&=
\left\{
Q_{img}=\operatorname{Perc}_{e}(F),\
Q_{prior}=\operatorname{Perc}_{e}(F^p;Q_{img})
\right\}.
\end{aligned}
\label{eq:dual_query}
\end{equation}

The term \emph{dual-query} denotes the two semantic families $\mathcal Q_H$ and $\mathcal Q_E$, rather than two individual tensors. Their source-specific members retain input provenance: the first family represents plausible findings, whereas the second represents patient-specific support.

\subsection{Source-Aware Fusion and Report Generation}
\label{subsec:source_fusion}

The four core queries in Eq.~\ref{eq:dual_query} are marked with learned source embeddings before fusion. Let $\mathcal A$ denote the sources enabled in a model configuration; the optional scanpath and anatomical queries described below may be appended to the four core sources. At each latent position $n$, source-aware fusion is
\begin{equation}
\begin{aligned}
U_n&=\operatorname{Stack}\!
\left(\{Q_{s,n}+\epsilon_s:s\in\mathcal A\}\right),\\
Q_{fused,n}&=\operatorname{mean}\!
\left(\operatorname{MHA}(U_n,U_n,U_n)\right).
\end{aligned}
\label{eq:source_fusion}
\end{equation}
Source embeddings preserve provenance during fusion. A GPT-2 decoder conditions on $Q_{fused}$ to generate the report autoregressively.

\subsection{Auxiliary Grounding and Training}
\label{subsec:auxiliary_training}

\paragraph{Optional scanpath refinement.}
The regional memory transfers gaze semantics to all studies but intentionally discards the original viewing order. When instance-level eye tracking is available, a lightweight scanpath encoder represents normalized fixation position, log-normalized duration, relative order, and grid identity, together with an accumulated duration map and valid-token mask, as a supporting query $Q_{eye}$. A gaze-status embedding distinguishes observed scanpaths from padded missing inputs, so absence is not interpreted as zero attention.

\paragraph{Auxiliary anatomical grounding.}
To encourage region-specific evidence, $N_r=35$ learnable anatomical queries attend to the visual patches and predict $N_a=20$ imaging attributes. Only explicitly observed Chest ImaGenome region-attribute pairs contribute to a standard masked binary cross-entropy loss. The predicted region tokens, rather than the labels or masks, are compressed into $Q_{region}$ and may enter Eq.~\ref{eq:source_fusion}. Thus, anatomical labels and annotation masks are training-only supervision; neither is supplied at inference or concatenated to the report decoder.

\paragraph{Training objectives.}
Training proceeds in two stages. Stage~1 aligns visual and report representations using a symmetric multi-positive contrastive loss $\mathcal L_{con}$, with studies from the same patient treated as positives. Stage~2 initializes from this checkpoint and jointly optimizes autoregressive generation, visual- and text-side disease consistency, optional scanpath grounding, and anatomical grounding:
\begin{equation}
\begin{aligned}
\mathcal L_{\mathrm{Stage\,1}}&=\mathcal L_{con},\\
\mathcal L_{\mathrm{Stage\,2}}&=\mathcal L_{gen}
+\lambda_v\mathcal L_{vis}
+\lambda_t\mathcal L_{text}\\
&\quad+\lambda_g\mathcal L_{gaze}
+\lambda_r\mathcal L_{region}.
\end{aligned}
\label{eq:training_objective}
\end{equation}
Here, $\mathcal L_{vis}$ and $\mathcal L_{text}$ are standard disease-state cross-entropies. For scanpath-annotated samples, $\mathcal L_{gaze}$ is the weighted sum of the KL divergence between normalized target and predicted duration maps and the cosine distance between mean-pooled $Q_{img}$ and $Q_{eye}$. $\mathcal L_{region}$ is a binary cross-entropy averaged only over explicitly observed region-attribute pairs. The grounding terms are weighted more strongly early in training and reduced later so that sparse auxiliary annotations shape the representation without dominating language modeling; implementation parameters and loss schedules are provided in the supplementary material.

\begin{table*}[!t]
\centering
\small
\setlength{\tabcolsep}{3.5pt}
\begin{tabular*}{\textwidth}{@{\extracolsep{\fill}}lc ccc cccccc@{}}
\toprule
\multirow{2}{*}{Method (MIMIC-CXR)}
& \multirow{2}{*}{Venue}
& \multicolumn{3}{c}{\textbf{CE}}
& \multicolumn{6}{c}{\textbf{NLG}} \\
\cmidrule(lr){3-5} \cmidrule(lr){6-11}
&
& P & R & F1
& B-1 & B-2 & B-3 & B-4 & MTR & R-L \\
\midrule
R2Gen\cite{chen2020generating} & EMNLP20 & 0.333 & 0.273 & 0.276 & 0.353 & 0.218 & 0.145 & 0.103 &0.142 & 0.277 \\
R2GenCMN\cite{chen2021cross} & EMNLP21 & 0.334 & 0.275 & 0.278 & 0.353 & 0.218 & 0.148 & 0.106 & 0.142 & 0.278 \\
KiUT\cite{huang2023kiut} & CVPR23 & 0.371 & 0.318 & 0.321 & 0.393 & 0.243 & 0.159 & 0.113 & 0.160 & 0.285 \\
R2GenGPT\cite{wang2023r2gengpt}& Meta-Radio23 & 0.392 & 0.387 & 0.389 & 0.411 & 0.267 & 0.186 & 0.134 & 0.160 & 0.297 \\
MAN\cite{shen2024automatic}& AAAI24 & 0.411 & 0.398 & 0.389 & 0.396 & 0.244 & 0.162 & 0.115 & 0.151 & 0.274 \\
HERGen\cite{wang2024hergen}& ECCV24 & 0.415 & 0.301 & 0.317 & 0.395 & 0.248 & 0.169 & 0.122 & 0.156 & 0.285 \\
EKAGen\cite{bu2024instance} & CVPR24 & 0.517 & 0.483 & 0.499 & \underline{0.419} & 0.258 & 0.170 & 0.119 & 0.157 & 0.287 \\
DCG\cite{liang2024divide}& MM24 & 0.441 & 0.414 & 0.404 & 0.397 & 0.258 & 0.166 & 0.126 & 0.162 & 0.295 \\
MPO\cite{xiao2025radiology}& AAAI25 & 0.436 & 0.376 & 0.353 & 0.416 & 0.269 & 0.191 & 0.139 & 0.162 & 0.309 \\
DrLS\cite{zhang2025semantic}& MICCAI25 & --    & --    & 0.477 & -- & 0.240 & -- & 0.135 & 0.157 & 0.305 \\
MLRG$^\dagger$\cite{liu2025enhanced}& CVPR25  & \underline{0.549} & 0.468 & 0.505 & 0.411 & 0.277 & 0.204 & 0.158 & 0.176 & 0.320 \\
Gaze2Report (Konwer et al.~\citeyear{konwer2026gaze2report})& ISBI26 & 0.457 & 0.431 & 0.444 & \underline{0.419} & 0.272 & 0.192 & 0.137 & 0.167 & 0.303 \\
PriorRG$^\dagger$\cite{liu2026priorrg}& AAAI26  & 0.541 & 0.485 & 0.511 & 0.412 & \underline{0.290} & 0.220 & \underline{0.175} & 0.189 & \textbf{0.324} \\
\midrule
\method{} w/o Scanpath & -- & \underline{0.549} & \underline{0.520} & \underline{0.534} & \textbf{0.421} & \textbf{0.294} & \textbf{0.223} & \textbf{0.176} & \underline{0.192} & \underline{0.323} \\
\textbf{\method{} (Ours)} & -- & \textbf{0.552} & \textbf{0.525} & \textbf{0.538} & \textbf{0.421} & \textbf{0.294} & \underline{0.222} & \textbf{0.176} & \textbf{0.193} & \textbf{0.324} \\
\bottomrule
\end{tabular*}

\vspace{4pt}

\begin{tabular*}{\textwidth}{@{\extracolsep{\fill}}lc ccc ccccccc@{}}
\toprule
Method (Longitudinal-MIMIC)
& Venue
& P & R & F1
& B-1 & B-2 & B-3 & B-4 & MTR & R-L & CIDEr \\
\midrule
HERGen\cite{wang2024hergen} & ECCV24 & 0.523 & 0.418 & 0.464 & 0.389 & 0.242 & 0.163 & 0.117 & 0.155 & 0.282 & -- \\
HC-LLM\cite{liu2025hc} & AAAI25 & 0.415 & 0.358 & 0.360 & 0.406 & 0.260 & 0.178 & 0.127 & 0.162 & 0.285 & -- \\
MARE\cite{gao2026mare} & AAAI26 & 0.433 & 0.378 & 0.375 & 0.409 & \underline{0.265} & \underline{0.184} & \underline{0.133} & 0.161 & \underline{0.291} & \underline{0.271} \\
BiOTPrompt\cite{liu2026biotprompt} & CVPR26 & 0.471 & 0.424 & 0.417 & 0.397 & 0.253 & 0.174 & 0.126 & 0.155 & 0.285 & 0.236 \\
TIM\cite{dong2026tim} & CVPR26 & \textbf{0.563} & \underline{0.505} & \underline{0.511} & \textbf{0.430} & \underline{0.265} & 0.179 & 0.124 & \underline{0.185} & 0.287 & -- \\
\textbf{\method{} (Ours)} & -- & \underline{0.554} & \textbf{0.536} & \textbf{0.545} & \underline{0.425} & \textbf{0.293} & \textbf{0.218} & \textbf{0.171} & \textbf{0.192} & \textbf{0.318} & \textbf{0.393} \\
\bottomrule

\end{tabular*}
\caption{Results on MIMIC-CXR and Longitudinal-MIMIC. $^\dagger$ denotes evaluation using released or selected checkpoints on the official split. Best and second-best results are bold and underlined.}
\label{tab:mimic_cxr_comparison}

\vspace{6pt}

\centering
\small
\setlength{\tabcolsep}{0.5pt}
\begin{tabular*}{\textwidth}{@{\extracolsep{\fill}}lc ccccc ccccc@{}}
\toprule
\multirow{2}{*}{Method} & \multirow{2}{*}{Venue}
& \multicolumn{5}{c}{\textit{IU X-Ray}}
& \multicolumn{5}{c}{\textit{MIMIC-ABN}} \\
\cmidrule(lr){3-7}\cmidrule(lr){8-12}
& & P & R & F1 & RGC & GREEN
& P & R & F1 & RGC & GREEN \\
\midrule
RGRG & CVPR23
& -- & -- & -- & -- & --
& 0.241 & 0.223 & 0.214 & 0.051 & 0.079 \\
PromptMRG & AAAI24
& -- & -- & -- & -- & --
& 0.141 & 0.110 & 0.117 & 0.058 & 0.067 \\
CXRMate-ED & ACL25
& 0.494 & 0.581 & 0.534 & 0.192 & \underline{0.548}
& 0.386 & \textbf{0.464} & \underline{0.421} & 0.112 & 0.183 \\
Radar & ACL25
& 0.526 & \underline{0.605} & 0.563 & \underline{0.195} & 0.538
& 0.382 & 0.240 & 0.294 & 0.075 & 0.136 \\
MLRG & CVPR25
& \textbf{0.565} & 0.602 & \underline{0.583} & 0.183 & 0.506
& 0.405 & 0.288 & 0.336 & 0.095 & 0.144 \\
PriorRG & AAAI26
& 0.461 & 0.567 & 0.508 & 0.158 & 0.499
& \underline{0.427} & 0.396 & 0.411 & \underline{0.117} & \underline{0.204} \\
\textbf{\method{} (Ours)} & --
& \underline{0.553} & \textbf{0.642} & \textbf{0.594} & \textbf{0.199} & \textbf{0.597}
& \textbf{0.446} & \underline{0.417} & \textbf{0.431} & \textbf{0.125} & \textbf{0.207} \\
\bottomrule
\end{tabular*}
\caption{Complementary evaluation on IU X-Ray and MIMIC-ABN. All results are obtained by evaluating released or selected checkpoints on the same test sets. RGC denotes RadGraph Complete. Best and second-best values are bold and underlined.}
\label{tab:complementary_evaluation}
\end{table*}

\begin{table*}[t]
    \centering
    \small
    \setlength{\tabcolsep}{3pt}
        \begin{tabular*}{\textwidth}{@{\extracolsep{\fill}}lcccccccc@{}}
            \toprule
            \textbf{Experimental Condition}
            & \textbf{$N$}
            & \textbf{P}
            & \textbf{R}
            & \textbf{F1}
            & \textbf{B-1}
            & \textbf{B-4}
            & \textbf{CIDEr}
            & \textbf{R-L} \\
            \midrule

            \multicolumn{9}{l}{\textit{Core-component ablations (full test set)}} \\
            Without Stage-1 Alignment
            & 3,852 & 0.513 & 0.478 & 0.495
            & 0.388 & 0.147 & 0.291 & 0.299 \\

            Without Regional Gaze Memory
            & 3,852 & 0.484 & 0.482 & 0.483
            & 0.394 & 0.145 & 0.271 & 0.294 \\

            Without Anatomical Supervision
            & 3,852 & 0.552 & 0.492 & 0.521
            & 0.412 & 0.165 & 0.369 & 0.312 \\

            Single-Route Reasoning (Capacity-Matched)
            & 3,852 & 0.559 & 0.476 & 0.514
            & 0.392 & 0.151 & 0.321 & 0.301 \\

            \midrule
            \multicolumn{9}{l}{\textit{Scanpath input intervention (annotated subset)}} \\

            Observed Scanpath Input
            & 393 & \textbf{0.577} & \textbf{0.570} & \textbf{0.574}
            & \textbf{0.420} & \textbf{0.172} & \textbf{0.452} & \underline{0.314} \\

            Scanpath Branch Disabled
            & 393 & \underline{0.551} & \underline{0.532} & \underline{0.541}
            & \underline{0.419} & \textbf{0.172} & \underline{0.395} & \textbf{0.316} \\

            \midrule
            \multicolumn{9}{l}{\textit{Naturally unannotated subset (descriptive)}} \\

            Naturally Missing Scanpath
            & 3,459 & 0.549 & 0.520 & 0.534
            & 0.421 & 0.176 & 0.418 & 0.325 \\

            \midrule
            \multicolumn{9}{l}{\textit{Scanpath input intervention (full test set)}} \\

            All Scanpaths Marked Missing
            & 3,852 & \underline{0.549} & \underline{0.520} & \underline{0.534}
            & \textbf{0.421} & \textbf{0.176} & \textbf{0.417} & \underline{0.323} \\

            Full Model (Observed When Available)
            & 3,852 & \textbf{0.552} & \textbf{0.525} & \textbf{0.538}
            & \textbf{0.421} & \textbf{0.176} & \textbf{0.417} & \textbf{0.324} \\
            \bottomrule
        \end{tabular*}
    \caption{Core-component ablations and controlled scanpath input interventions on MIMIC-CXR. Ablations are compared with the Full Model; bold and underlined values mark the best and second-best results only within paired intervention blocks.}
    \label{tab:ablation}
\end{table*}

\section{Experiments}

\subsection{Experimental Protocol}

We train and select \method{} on MIMIC-CXR~\cite{johnson2019mimic}, then evaluate the resulting checkpoint and training-only memory unchanged on MIMIC-CXR, Longitudinal-MIMIC, MIMIC-ABN, and IU X-Ray, without evaluation-specific fine-tuning or memory updates. MIMIC-CXR comparisons use official checkpoints or reported results; Longitudinal-MIMIC follows reported baselines, while IU X-Ray and MIMIC-ABN comparisons use released checkpoints on identical test sets. IU X-Ray serves exclusively as the zero-shot external evaluation. Unless noted otherwise, controlled analyses alter only the designated input or pathway, holding model parameters and decoding settings fixed. Appendices~I, II, and XI provide dataset, metric, and implementation details.

We evaluate the central claim through in-domain and transfer performance, component ablations, and controlled tests of spatial alignment and functional memory use; optional scanpaths and anatomical supervision are analyzed separately.

\subsection{Main Results and Generalization}

Table~\ref{tab:mimic_cxr_comparison} reports results on MIMIC-CXR and Longitudinal-MIMIC; expanded MIMIC-CXR metrics are provided in Appendix~V.

On MIMIC-CXR, \method{} achieves the strongest clinical effectiveness (CE) precision, recall, and F1 among the compared methods. Relative to the strongest prior method, PriorRG~\cite{liu2026priorrg}, it improves CE recall from $0.485$ to $0.525$ and CE F1 from $0.511$ to $0.538$, while matching or improving the lexical metrics. These gains show that the proposed memory-and-reasoning pathway improves clinical content selection without trading off report fluency.

The same MIMIC-CXR-trained model also transfers effectively to Longitudinal-MIMIC without further training. It attains the highest CE recall ($0.536$) and F1 ($0.545$), as well as the best BLEU-2/3/4, METEOR, ROUGE-L, and CIDEr. This result demonstrates that reusable gaze-derived semantics remain beneficial when reporting is conditioned on temporally contextualized imaging.

\paragraph{External and abnormal-case evaluation.}
\label{subsec:complementary_evaluation}

Table~\ref{tab:complementary_evaluation} extends this analysis to zero-shot external transfer on IU X-Ray and to abnormal-case reporting on MIMIC-ABN, again without evaluation-specific adaptation. We report CE, RadGraph Complete, and GREEN to capture label-level correctness, entity-relation completeness, and report-level factual quality.

On MIMIC-ABN, \method{} improves over PriorRG by $1.9$, $2.1$, and $2.0$ percentage points in CE precision, recall, and F1, respectively. Although CXRMate-ED has the highest recall, \method{} achieves the best F1, RadGraph Complete, and GREEN, indicating a stronger balance between abnormality coverage and factual report quality.

On the external IU X-Ray test set, \method{} obtains the highest CE recall and F1, RadGraph Complete, and GREEN. The consistent advantage across these complementary metrics supports the transferability of the learned gaze memory under domain shift. Appendix~IV provides the expanded macro/micro CE, lexical, GREEN, and RadGraph breakdown, and Appendix~IX details the blind LLM evaluation protocol.

\subsection{Component and Mechanistic Analysis}
\label{subsec:mechanistic_analysis}

\paragraph{Core-component ablations.}
The first block of Table~\ref{tab:ablation} isolates the components that operationalize reusable gaze knowledge on the full MIMIC-CXR test set. Removing the regional gaze memory causes the largest degradation, lowering CE F1 from $0.538$ to $0.483$ and CIDEr from $0.417$ to $0.271$. This gap establishes the regional memory as the principal source of the improvement. Stage~1 alignment is also necessary for effective transfer: removing it lowers CE F1 to $0.495$ and CIDEr to $0.291$.

The dual-query organization further matters beyond model capacity. Replacing the hypothesis-evidence families with a capacity-matched single reasoning route reduces CE F1 to $0.514$ and CIDEr to $0.321$. Separating retrieved, prior-like hypotheses from patient-specific image evidence therefore provides a more effective basis for generation than pooling the same representational capacity into one route. Removing anatomical supervision yields a smaller but consistent reduction (CE F1 $0.521$, CIDEr $0.369$), showing that training-only region-attribute supervision strengthens, rather than replaces, the memory-based pathway.

\paragraph{Disease-conditioned selection changes clinical content.}
We isolate disease-conditioned selection while holding images, gaze memory, model parameters, and decoding settings fixed. The \emph{No disease selection} control retains the gaze-semantic pathway but mean-pools its values independently of predicted disease states; \emph{Uniform states} replaces each four-state distribution with $(0.25,0.25,0.25,0.25)$. As shown in Table~\ref{tab:disease_condition_intervention}, removing disease-dependent selection changes $41.2\%$ of reports and $24.6\%$ of their extracted clinical label vectors, and reduces CE F1 by $0.0061$ with a paired $95\%$ CI excluding zero. Uniform states cause a smaller, borderline decrease whose CI narrowly crosses zero. In contrast, lexical overlap is nearly unchanged (BLEU-4: $0.1757$ vs. $0.1767$; CIDEr: $0.4171$ vs. $0.4219$ for the full model and no-selection control). Thus, disease-conditioned selection acts primarily on the clinical findings expressed by the hypothesis-driven family rather than on surface realization.

\begin{table}[t]
\centering
{\small
\setlength{\tabcolsep}{2pt}
\begin{tabular}{@{}lcccc@{}}
\toprule
Condition & F1 & 95\% CI & Rep. chg. & CE chg. \\
\midrule
Pred. states & \textbf{0.5384} & -- & -- & -- \\
No select. & 0.5324 & [$-0.0103,-0.0016$] & 41.2\% & 24.6\% \\
Uniform states & \underline{0.5345} & [$-0.00769,0.00002$] & 39.1\% & 22.6\% \\
\bottomrule
\end{tabular}
}
\caption{Inference-time disease-conditioning interventions on $3{,}852$ studies. CIs are paired bootstrap intervals for F1 differences from the full model; Rep. chg. and CE chg. denote changed reports and label vectors.}
\label{tab:disease_condition_intervention}
\end{table}

\paragraph{Anatomical supervision learns transferable region-indexed attributes.}
Appendix~II reports the auxiliary head on explicitly observed region-attribute pairs, treating unobserved pairs as unknown. Macro AUROC/AUPRC/F1 reach $0.8519/0.8416/0.8033$ on Chest ImaGenome silver labels and $0.9070/0.7852/0.7051$ on the non-training physician-gold subset, indicating that named-region queries retain information beyond frequent global findings. This analysis measures region-indexed attribute prediction rather than free-form localization.

\paragraph{Gains concentrate on clinically consequential findings.}
Appendix~II.A gives the complete disease-wise comparison with released PriorRG reports~\cite{liu2026priorrg}. We align both outputs to the same $3{,}852$ test studies by DICOM identifier and apply one CheXbert implementation to all generated and reference reports. This protocol exactly reproduces the aggregate PriorRG scores in Table~\ref{tab:mimic_cxr_comparison}. \method{} raises micro-F1 from $0.5114$ to $0.5384$, with significant gains in lung opacity ($+0.0626$), pneumonia ($+0.0931$), atelectasis ($+0.0765$), and pleural effusion ($+0.0481$), whose confidence intervals remain above zero. Edema and pneumothorax improve numerically but have wider intervals, while the small cardiomegaly difference is inconclusive. The aggregate advantage therefore reflects stronger recovery of several clinically consequential positive findings rather than a uniform shift across labels.

\subsection{Controlled Analysis of Gaze Signals}
\label{subsec:scanpath_availability}

\paragraph{Optional scanpath availability.}
We characterize the contribution of instance-level scanpaths with two inference-time interventions. On the same $393$ scanpath-annotated studies, we disable the scanpath branch while keeping all other inputs and parameters fixed. On the full test set, we replace every available scanpath with an explicit missing input while retaining the branch and its learned missing-status mechanism. The first intervention isolates the value of observed scanpaths; the second evaluates the system without any instance-level scanpath content.

As shown in Table~\ref{tab:ablation}, observed scanpaths improve CIDEr by $0.056$ and CheXbert-all micro-F1 by $0.032$ on the annotated subset, with little change in BLEU-4. Conversely, marking all scanpaths as missing across the full test set reduces micro-F1 by only $0.005$ and leaves lexical metrics nearly unchanged. Scanpaths thus refine clinical content selection when available, while the principal benefit remains available to ordinary image-only studies through the reusable memory.

\paragraph{Spatially matched gaze memory.}
\label{subsec:gaze_memory_controls}

The central mechanism is not generic access to report text, but preservation of the correspondence between a gaze-associated concept and the region where it was observed. Table~\ref{tab:gaze_kb_controls} compares global report text, global gaze text, spatially shuffled gaze-text grids, value-shuffled gaze text, and the proposed matched-grid Gaze-KB. The matched grid is best on every reported metric, reaching CE F1 $0.538$, CIDEr $0.417$, and RadGraph Complete $0.242$. Global gaze text yields only a small improvement over global report text. Crucially, shuffling grid locations weakens the clinical-semantic gains despite retaining exactly the same gaze-text entries, and shuffling memory values degrades every metric further.

Shuffled-grid retrieval remains non-trivial because regional sub-memories overlap: gaze-derived sentences and semantically similar or spatially nonspecific descriptions can recur across cells, allowing misrouted queries to retrieve relevant text by chance. Even under this conservative control, the matched grid improves every metric and yields particularly clear CheXbert gains. Correct spatial correspondence consequently contributes beyond accidental semantic overlap or the addition of generic clinical text. Further analyses of memory text source and spatial granularity are provided in Supplementary Appendix~VI.

\begin{table}[t]
    \centering
    \fontsize{9}{10.5}\selectfont
    \setlength{\tabcolsep}{1.5pt}
    \renewcommand{\arraystretch}{1.08}
    \begin{tabular*}{\columnwidth}{@{\extracolsep{\fill}}lccccccc@{}}
        \toprule
        \multirow{2}{*}{Memory setting} &
        \multicolumn{2}{c}{NLG} &
        \multicolumn{4}{c}{CheXbert} &
        \multicolumn{1}{c}{Graph} \\
        \cmidrule(lr){2-3}\cmidrule(lr){4-7}\cmidrule(l){8-8}
        & B-1 & C & P & R & F1 & Acc & RGC \\
        \midrule
        Report/global
        & 0.399 & 0.341 & 0.505 & 0.385 & 0.437 & 0.266 & 0.219 \\
        Report/shuffled
        & 0.400 & 0.382 & 0.501 & 0.432 & 0.464 & 0.275 & \underline{0.225} \\
        Gaze/global
        & 0.399 & 0.345 & 0.508 & 0.386 & 0.439 & 0.267 & 0.219 \\
        Gaze/shuffled
        & \underline{0.411} & \underline{0.407} & \underline{0.509} &
        \underline{0.459} & \underline{0.483} & \underline{0.282} & 0.221 \\
        Gaze/value shuffle
        & 0.391 & 0.309 & 0.493 & 0.323 & 0.390 & 0.201 & 0.182 \\
        \midrule
        \textbf{Matched (Ours)}
        & \textbf{0.421} & \textbf{0.417} & \textbf{0.552} &
        \textbf{0.525} & \textbf{0.538} & \textbf{0.304} & \textbf{0.242} \\
        \bottomrule
    \end{tabular*}
    \caption{Gaze-text memory controls. B-1 and C denote BLEU-1 and CIDEr; P, R, F1, and Acc are CheXbert scores; RGC denotes RadGraph Complete. Best and second-best values are bold and underlined.}
    \label{tab:gaze_kb_controls}
\end{table}

\begin{figure}[!ht]
    \centering
    \includegraphics[width=\columnwidth]{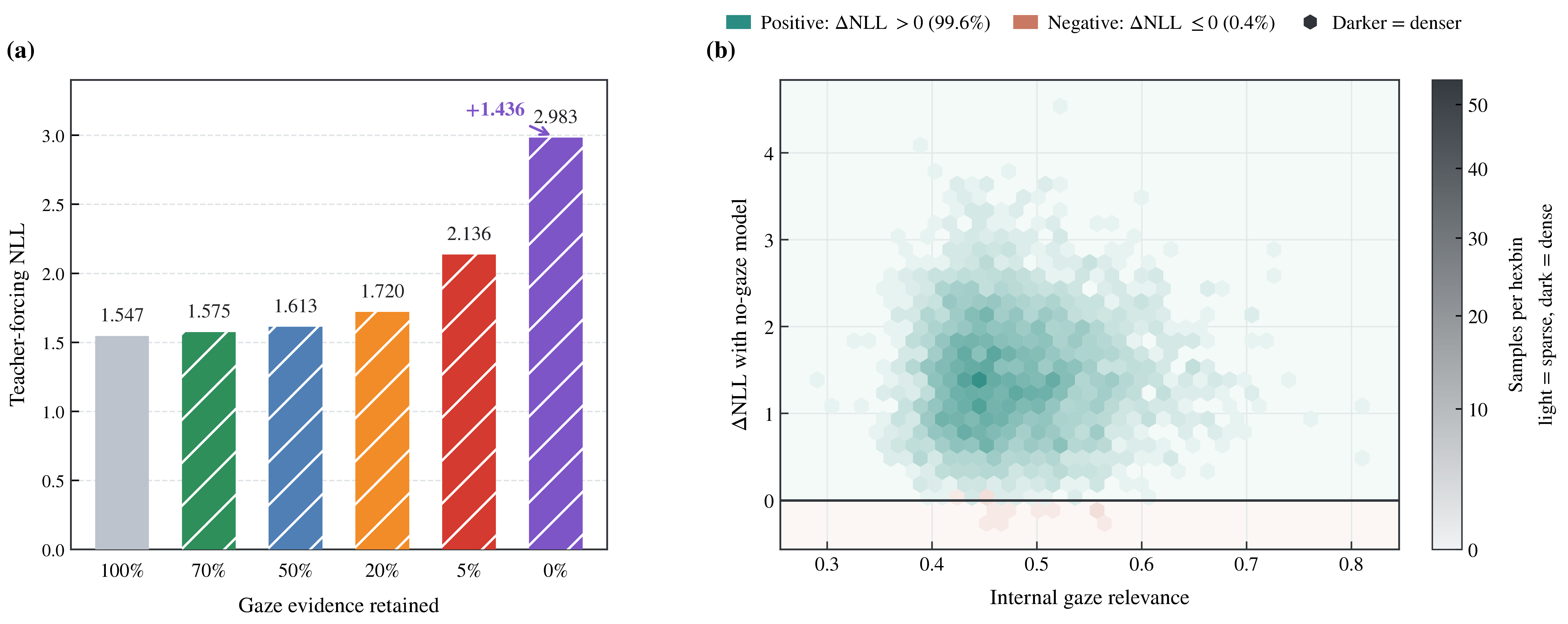}
    \caption{Inference-time removal of reconstructed gaze evidence. (a) Mean teacher-forcing NLL versus retained evidence. (b) Internal gaze relevance versus per-study $\Delta$NLL after full removal; positive values indicate worse reference-report likelihood, and darker bins contain more studies.}
    \label{fig:gaze_percent}
\end{figure}

\paragraph{Functional dependence on retrieved evidence.}
\label{subsec:kb_intervention}

We progressively remove reconstructed gaze evidence while retaining the checkpoint and every other input. Figure~\ref{fig:gaze_percent}(a) shows a monotonic increase in mean teacher-forcing NLL, from $1.547$ at $100\%$ retained evidence to $1.613$ at $50\%$ and $2.983$ at $0\%$. With complete removal, $99.6\%$ of studies have a positive $\Delta$NLL relative to the full-evidence condition. Figure~\ref{fig:gaze_percent}(b) relates this per-study degradation to internal gaze relevance. This dose-response pattern establishes functional dependence on the retrieved gaze signal, rather than an unused auxiliary representation.

\FloatBarrier

\section{Conclusion}

We introduced \method{}, which converts sparse gaze-transcript alignments into reusable regional semantic memory and separates retrieved hypothesis cues from patient-specific image evidence before source-aware fusion. This turns expert viewing behavior into a training-only resource for ordinary studies rather than a mandatory test-time input. Across in-domain, longitudinal, abnormal-case, and zero-shot external evaluations, \method{} improves clinical report quality; controlled shuffling and removal interventions confirm reliance on matched gaze-region semantics. Optional scanpaths and anatomical supervision further support grounding. A limitation is that spatial transfer relies on the broadly regular anatomy of chest radiographs. Future work will extend the framework to radiographs with atypical anatomy or acquisition geometry and to cross-institutional memory transfer.

\section*{Acknowledgments}

Funded by Natural Science Foundation of Sichuan Province (2026NSFSC0426), National Natural Science Foundation of China (U25A20439) and Fundamental Research Funds for the Central Universities Project (2025ZJJBKY003).

\bibliography{aaai2027}
\end{document}


\onecolumn
\begin{center}
{\Large\bfseries
ReGaze: Reusable Gaze Memory for\\Hypothesis-Evidence
Dual-Query Radiology Report Generation\par}
\vspace{5pt}
{\large\bfseries Supplementary Material\par}
\vspace{7pt}
\begingroup
\newcommand{\equalcontrib}{\textsuperscript{*}}
\newcommand{\corresponding}{\textsuperscript{\dag}}
\makeatletter
{\large\bfseries \@author\par}
\medskip
\aaai@affiliations\par
\makeatother
\smallskip
\textsuperscript{*}These authors contributed equally.\quad
\textsuperscript{\dag}Corresponding author.
\endgroup
\end{center}
\vspace{8pt}

\section{Dataset Statistics}
\label{app:dataset_statistics}

Table~\ref{tab:dataset_splits} reports the exact local annotations used by the
experiments. We use MIMIC-CXR~\cite{johnson2019mimic},
Longitudinal-MIMIC following prior longitudinal report-generation
evaluations~\cite{wang2024hergen,dong2026tim}, MIMIC-ABN following the
abnormality-focused evaluation protocol of~\cite{liang2024divide},
IU X-Ray~\cite{demner2016preparing}, and
MIMIC-Eye~\cite{PhysioNet-mimic-eye-multimodal-datasets-1.0.0}. Counts are
study/report level unless stated otherwise. The MIMIC-CXR split is
patient-disjoint. Longitudinal-MIMIC uses the same training and validation
pools and retains the $3{,}357$ test studies for which a valid prior study is
available. MIMIC-ABN is an abnormality-focused benchmark. IU X-Ray uses one
report as one example.

\begin{table}[!htbp]
\centering
\small
\setlength{\tabcolsep}{8pt}
\begin{tabular}{lrrrrl}
\toprule
Dataset & Train & Validation & Test & Total used & Counting unit / role \\
\midrule
MIMIC-CXR & 240,197 & 2,113 & 3,852 & 246,162 & study; training and primary evaluation \\
Longitudinal-MIMIC & 240,197 & 2,113 & 3,357 & 245,667 & study; test restricted to valid-prior cases \\
MIMIC-ABN & 69,641 & 586 & 844 & 71,071 & study; abnormality-focused evaluation \\
IU X-Ray & 2,069 & 296 & 590 & 2,955 & report; external evaluation \\
MIMIC-Eye (gaze-linked) & 3,140 & 18 & 531 & 3,689 & unique image; gaze resource \\
\bottomrule
\end{tabular}
\caption{Splits of all datasets used in the paper, plus MIMIC-Eye.}
\label{tab:dataset_splits}
\end{table}

\subsection{MIMIC-Eye Composition and Coverage}

The local MIMIC-Eye release~\cite{PhysioNet-mimic-eye-multimodal-datasets-1.0.0}
contains 3,192 subjects, 29,155 studies, and 44,040 radiographs after merging
the per-patient split files. The gaze-linked subset contains 3,689 unique
radiographs. REFLACX may contain repeated reading sessions for the same
radiograph, so its session count is larger than its unique-image count.
EyeGaze contains one session per linked image in the local release. The two
sources can overlap; therefore their unique-image counts are reported
separately from the union.

\begin{table}[!htbp]
\centering
\small
\setlength{\tabcolsep}{4pt}
\begin{tabular}{lrrrr}
\toprule
MIMIC-Eye unit & Train & Val. & Test & Total \\
\midrule
All subjects & 2,975 & 18 & 199 & 3,192 \\
All studies & 26,177 & 162 & 2,816 & 29,155 \\
All radiographs & 39,426 & 237 & 4,377 & 44,040 \\
\midrule
REFLACX sessions & 2,448 & 18 & 586 & 3,052 \\
REFLACX unique images & 2,084 & 10 & 522 & 2,616 \\
EyeGaze sessions/images & 1,064 & 8 & 11 & 1,083 \\
Gaze-linked image union & 3,140 & 18 & 531 & 3,689 \\
\bottomrule
\end{tabular}
\caption{Composition of the local MIMIC-Eye release. ``Val.'' denotes the
validation split.}
\label{tab:mimic_eye_statistics}
\end{table}

After ID matching and scanpath-feature construction, instance-level scanpaths
are available for 2,329/13/393 MIMIC-CXR train/validation/test studies. These
counts are smaller than the raw gaze-linked counts because the model-level
coverage additionally requires a valid report-generation example and a
successfully constructed scanpath feature. The Gaze-KB is constructed
exclusively from the 2,329 gaze--transcript studies in the training split.
Neither validation nor test gaze records, transcripts, or reports enter the
memory; the 13 validation and 393 test scanpaths are used only as optional
instance-level inputs for their own studies.

Disease states from~\cite{jin2024promptmrg} provide auxiliary training
supervision. Chest ImaGenome-style region--attribute labels
\cite{PhysioNet-chest-imagenome-1.0.0} cover
143,196/1,242/2,417 train/validation/test studies
(59.62\%/58.78\%/62.75\%). Only annotated pairs contribute to the masked
training loss. Region labels and annotation masks are never used at inference
or supplied to the report decoder.

The reported split-wise scanpath counts describe annotation availability, not
the contents of the Gaze-KB. The context-completion memory is also built only
from MIMIC-CXR training records and is queried only when history or indication
is absent. Thus, neither memory contains validation/test gaze, transcripts,
clinical context, reference reports, disease labels, or generation targets.
The model is trained and selected only on the MIMIC-CXR training and validation
splits, and the memory is constructed only from MIMIC-CXR training records.
Longitudinal-MIMIC and MIMIC-ABN provide longitudinal and abnormality-focused
evaluations derived from the MIMIC-CXR setting; neither uses additional
fine-tuning, memory construction, or parameter updates. IU X-Ray is used
exclusively for external zero-shot evaluation, likewise without target-dataset
adaptation.

\FloatBarrier

\section{Evaluation Metrics and Statistical Protocol}
\label{app:evaluation_protocol}

We follow~\cite{liang2024divide} and report lexical and clinical metrics.
BLEU-$n$~\cite{papineni2002bleu}, METEOR~\cite{denkowski2011meteor},
ROUGE-L~\cite{lin2004rouge}, and CIDEr measure overlap with reference reports.
For clinical efficacy (CE), CheXbert~\cite{smit2020chexbert} extracts 14
observations from generated and reference reports, from which micro-averaged
precision, recall, and F1 are computed. RadGraph and GREEN complement CE across
the evaluated benchmarks and targeted controls by measuring entity--relation
completeness and report-level factual quality.

The auxiliary anatomical head is evaluated as region-indexed attribute
prediction. Only explicitly annotated region--attribute pairs are scored;
unannotated pairs remain unknown. Because annotation frequency and class
prevalence vary substantially across attributes, we report pooled micro and
attribute-averaged macro AUROC, AUPRC, and F1 at a $0.5$ threshold, treating
the macro scores as the more conservative summary. Fixed-checkpoint
disease-conditioning interventions and disease-wise comparisons with PriorRG
use 2,000 paired sample-level bootstrap resamples to estimate 95\% confidence
intervals for CE F1 differences.

\paragraph{Anatomical grounding evaluation.}
Table~\ref{tab:anatomical_grounding_appendix} evaluates the auxiliary head on
explicitly observed region--attribute pairs; unobserved pairs are treated as
unknown. Macro scores are emphasized because micro averages partly reflect
high and heterogeneous attribute prevalence. The physician-gold images are
excluded from training. This evaluation measures region-indexed attribute
prediction.

\begin{table}[!htbp]
\centering
\small
\setlength{\tabcolsep}{8pt}
\begin{tabular}{lrrr}
\toprule
Labels / averaging & AUROC & AUPRC & F1 \\
\midrule
\multicolumn{4}{l}{\textit{Chest ImaGenome silver: 2,417 images; 43,684 pairs}} \\
\quad Micro & 0.9681 & 0.9775 & 0.9251 \\
\quad Macro & 0.8519 & 0.8416 & 0.8033 \\
\midrule
\multicolumn{4}{l}{\textit{Physician gold, non-training: 121 images; 2,109 pairs}} \\
\quad Micro & 0.9692 & 0.9689 & 0.8983 \\
\quad Macro & 0.9070 & 0.7852 & 0.7051 \\
\bottomrule
\end{tabular}
\caption{Region-indexed attribute prediction on observed labels. Macro scores
average attributes containing both classes.}
\label{tab:anatomical_grounding_appendix}
\end{table}

\subsection{Disease-Wise Clinical Efficacy}
\label{app:diseasewise_efficacy}

Table~\ref{tab:diseasewise_generation} localizes the aggregate clinical gain
using the released PriorRG reports~\cite{liu2026priorrg}. We align both
methods' outputs with the same $3{,}852$ MIMIC-CXR test samples by DICOM
identifier and apply the same CheXbert implementation to all generated and
reference reports. The aggregate row exactly reproduces the PriorRG score
reported in the main paper. We report all 14 CheXbert observations, including
``No Finding,'' to remain directly comparable with the main table. Positive
differences with nominal paired
$95\%$ CIs above zero occur for lung opacity, pneumonia, atelectasis, and
pleural effusion; the remaining condition-level intervals cross zero. The
aggregate gain is concentrated in several consequential findings.

\begin{table}[!htbp]
\centering
\small
\setlength{\tabcolsep}{7pt}
\begin{tabular}{lrrrr}
\toprule
Condition & Pos. & Ours F1 & PriorRG F1 & 95\% CI for F1 diff. \\
\midrule
Standard CE micro (14 labels) & -- & \textbf{0.5384} & \underline{0.5114} & [0.0177, 0.0367] \\
Enlarged cardiomediastinum & 1,026 & \underline{0.3755} & \textbf{0.3791} & [$-0.0346$, 0.0279] \\
Cardiomegaly & 1,539 & \underline{0.6417} & \textbf{0.6487} & [$-0.0264$, 0.0118] \\
Lung opacity & 1,432 & \textbf{0.4900} & \underline{0.4274} & [0.0325, 0.0934] \\
Lung lesion & 263 & \underline{0.0990} & \textbf{0.1003} & [$-0.0628$, 0.0611] \\
Edema & 856 & \textbf{0.4880} & \underline{0.4694} & [$-0.0151$, 0.0515] \\
Consolidation & 339 & \textbf{0.2282} & \underline{0.2279} & [$-0.0585$, 0.0610] \\
Pneumonia & 459 & \textbf{0.3359} & \underline{0.2429} & [0.0441, 0.1407] \\
Atelectasis & 1,127 & \textbf{0.5363} & \underline{0.4598} & [0.0482, 0.1050] \\
Pneumothorax & 100 & \textbf{0.4064} & \underline{0.3478} & [$-0.0373$, 0.1600] \\
Pleural effusion & 1,288 & \textbf{0.7206} & \underline{0.6725} & [0.0285, 0.0685] \\
Pleural other & 168 & \underline{0.0969} & \textbf{0.1057} & [$-0.0773$, 0.0591] \\
Fracture & 184 & \textbf{0.1048} & \underline{0.0741} & [$-0.0300$, 0.0966] \\
Support devices & 1,332 & \textbf{0.7654} & \underline{0.7614} & [$-0.0141$, 0.0213] \\
No finding & 253 & \underline{0.3353} & \textbf{0.3528} & [$-0.0605$, 0.0243] \\
\bottomrule
\end{tabular}
\caption{Complete 14-condition CE comparison on the $3{,}852$-sample
MIMIC-CXR test set. Pos. is the number of positive reference-report labels;
CheXbert positive and uncertain states are counted as positive. The better and
lower F1 values in each row are bold and underlined, respectively. Released
PriorRG and our reports are aligned by DICOM identifier and evaluated with the
same CheXbert implementation. CIs describe the paired F1 difference (ours
minus PriorRG) and are nominal paired-bootstrap intervals from $2{,}000$
resamples.}
\label{tab:diseasewise_generation}
\end{table}

\FloatBarrier

\section{Gaze Knowledge-Base Statistics}
\label{app:gaze_statistics}

We vary the spatial resolution from $1\!\times\!1$ to $8\!\times\!8$, yielding
1, 4, 9, 16, 25, 36, 49, and 64 position-specific sub-memories. A raw row is a
temporally matched fixation-cluster--sentence pair assigned to a spatial cell.
Every resolution is deterministically rebuilt from the same 9,748 canonical
assignments and their cached sentence embeddings. We exclude the same 1,874
validation/test assignments once before repartitioning, leaving 7,874 training
rows for every resolution, and then remove normalized duplicate sentence
strings independently within each cell. Thus, only spatial cell assignment and
the resulting cell-local duplicate count can vary across resolutions.

\subsection{Detailed $5\!\times\!5$ Spatial Distribution}

The configuration used for the detailed audit contains 5,165 normalized
768-dimensional sentence embeddings across 25 cells. Table~\ref{tab:gaze_5x5}
shows the complete per-cell accounting. ``Kept'' is the number remaining after
retaining only training-split rows but before cell-wise sentence deduplication.

\begin{table}[!htbp]
\centering
\small
\setlength{\tabcolsep}{7pt}
\begin{tabular}{crrrrrr}
\toprule
Grid resolution & Sub-memories & Raw rows & Val./test rows removed & Training rows & Duplicates removed & Final entries \\
\midrule
$1\!\times\!1$ & 1  & 9,748 & 1,874 & 7,874 & 4,765 & 3,109 \\
$2\!\times\!2$ & 4  & 9,748 & 1,874 & 7,874 & 3,291 & 4,583 \\
$3\!\times\!3$ & 9  & 9,748 & 1,874 & 7,874 & 2,852 & 5,022 \\
$4\!\times\!4$ & 16 & 9,748 & 1,874 & 7,874 & 2,879 & 4,995 \\
$5\!\times\!5$ & 25 & 9,748 & 1,874 & 7,874 & 2,709 & 5,165 \\
$6\!\times\!6$ & 36 & 9,748 & 1,874 & 7,874 & 2,660 & 5,214 \\
$7\!\times\!7$ & 49 & 9,748 & 1,874 & 7,874 & 2,640 & 5,234 \\
$8\!\times\!8$ & 64 & 9,748 & 1,874 & 7,874 & 2,625 & 5,249 \\
\bottomrule
\end{tabular}
\caption{Gaze-KB statistics from one to 64 spatial sub-memories. Deduplication
is performed independently within each position-specific sub-memory.}
\label{tab:gaze_scale_statistics}
\end{table}

\begin{table}[!htbp]
\centering
\small
\setlength{\tabcolsep}{3pt}
\begin{tabular}{%
>{\raggedleft\arraybackslash}p{0.031\textwidth}
>{\raggedleft\arraybackslash}p{0.043\textwidth}
>{\raggedleft\arraybackslash}p{0.038\textwidth}
>{\raggedleft\arraybackslash}p{0.038\textwidth}
>{\raggedleft\arraybackslash}p{0.038\textwidth}
>{\raggedleft\arraybackslash}p{0.038\textwidth}
@{\hspace{0.8em}}|@{\hspace{0.8em}}
>{\raggedleft\arraybackslash}p{0.031\textwidth}
>{\raggedleft\arraybackslash}p{0.043\textwidth}
>{\raggedleft\arraybackslash}p{0.038\textwidth}
>{\raggedleft\arraybackslash}p{0.038\textwidth}
>{\raggedleft\arraybackslash}p{0.038\textwidth}
>{\raggedleft\arraybackslash}p{0.038\textwidth}}
\toprule
Cell & Raw & Excl. & Kept & Dup. & Final & Cell & Raw & Excl. & Kept & Dup. & Final \\
\midrule
1  & 62   & 7   & 55  & 0   & 55  & 14 & 1,162 & 218 & 944 & 331 & 613 \\
2  & 130  & 30  & 100 & 28  & 72  & 15 & 214   & 32  & 182 & 11  & 171 \\
3  & 113  & 25  & 88  & 6   & 82  & 16 & 286   & 47  & 239 & 57  & 182 \\
4  & 158  & 30  & 128 & 39  & 89  & 17 & 669   & 123 & 546 & 234 & 312 \\
5  & 41   & 7   & 34  & 0   & 34  & 18 & 274   & 49  & 225 & 57  & 168 \\
6  & 106  & 20  & 86  & 17  & 69  & 19 & 803   & 167 & 636 & 275 & 361 \\
7  & 1,010& 173 & 837 & 393 & 444 & 20 & 407   & 67  & 340 & 94  & 246 \\
8  & 900  & 161 & 739 & 272 & 467 & 21 & 35    & 6   & 29  & 0   & 29 \\
9  & 976  & 211 & 765 & 359 & 406 & 22 & 27    & 6   & 21  & 6   & 15 \\
10 & 85   & 15  & 70  & 17  & 53  & 23 & 28    & 7   & 21  & 1   & 20 \\
11 & 179  & 32  & 147 & 5   & 142 & 24 & 81    & 20  & 61  & 12  & 49 \\
12 & 1,134& 237 & 897 & 310 & 587 & 25 & 52    & 11  & 41  & 0   & 41 \\
13 & 816  & 173 & 643 & 185 & 458 &    &       &     &     &     &     \\
\midrule
\multicolumn{2}{r}{Total raw:} & \multicolumn{2}{l}{9,748} &
\multicolumn{2}{r}{Val./test removed: 1,874} &
\multicolumn{2}{r}{Kept: 7,874} &
\multicolumn{2}{r}{Duplicates: 2,709} &
\multicolumn{2}{r}{Final: 5,165} \\
\bottomrule
\end{tabular}
\caption{Complete per-cell statistics for the $5\!\times\!5$ Gaze-KB.}
\label{tab:gaze_5x5}
\end{table}

The distribution is strongly non-uniform: central thoracic cells contain most
entries, whereas corner and boundary cells are sparse. This is expected for
frontal chest radiographs and supports position-specific retrieval: a single
global memory would mix common central descriptions with less frequent
location-specific evidence. The imbalance concerns memory capacity; each query
patch searches only its corresponding sub-memory.

\FloatBarrier

\section{Expanded Evaluation Results}
\label{app:expanded_results}

\begin{figure}[!htbp]
\centering
\includegraphics[width=0.85\textwidth,keepaspectratio]{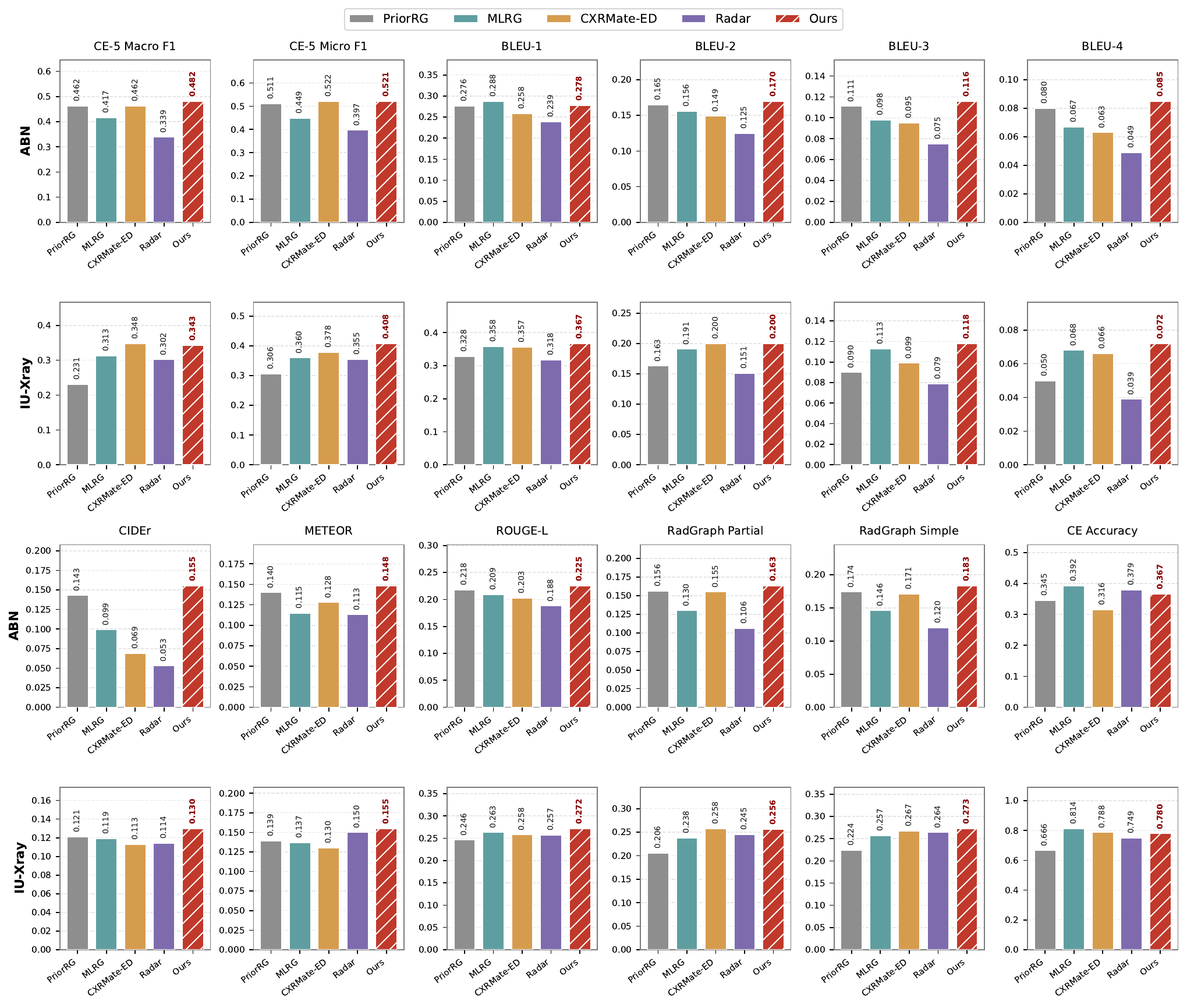}
\caption{Expanded comparison on MIMIC-ABN (ABN) and IU X-Ray. The top
two rows report clinical efficacy; the bottom two rows report GREEN,
ROUGE-L, BLEU-2, METEOR, and RadGraph Partial/Complete. Values are shown above
each bar.}
\label{fig:expanded_external_metrics}
\end{figure}

Figure~\ref{fig:expanded_external_metrics} expands the evaluation to
macro and micro clinical efficacy, lexical overlap, GREEN, and RadGraph. On
MIMIC-ABN, \method{} is best on four of six clinical
panels and all six language/factuality panels. On IU X-Ray, \method{} gives the best CE-all macro F1,
CE-all micro F1, CE-all micro recall, and CE-all macro recall;

\FloatBarrier

\section{Expanded MIMIC-CXR Metrics}
\label{app:mimic_extended_metrics}

Table~\ref{tab:mimic_extended_metrics} complements the main comparison with
metrics omitted there for space: five-label CheXbert F1, macro-averaged
14-label CheXbert scores, three RadGraph matching variants, and CIDEr. All
values are recomputed from the available generated
reports with the same local evaluation pipeline. All rows contain the 3,852
reports aligned to our local MIMIC-CXR test annotation. For methods with
officially released MIMIC-CXR test-set prediction reports, we use those reports
directly; otherwise, we generate reports by running the officially released
weights under the official inference settings on this test split.

\begin{table}[!htbp]
\centering
\scriptsize
\setlength{\tabcolsep}{3.2pt}
\begin{tabular}{lrrrrrrrrrr}
\toprule
\multirow{2}{*}{Method} &
\multirow{2}{*}{$N$} &
\multicolumn{2}{c}{CheXbert-5 F1} &
\multicolumn{3}{c}{CheXbert-all Macro} &
\multicolumn{3}{c}{RadGraph F1} &
\multirow{2}{*}{CIDEr} \\
\cmidrule(lr){3-4}\cmidrule(lr){5-7}\cmidrule(lr){8-10}
& & Micro & Macro & P & R & F1 & Simple & Partial & Complete & \\
\midrule
PriorRG
& 3,852 & \secondval{0.5621} & \secondval{0.4957} & 0.4286
& \secondval{0.3683} & \secondval{0.3764}
& \secondval{0.3225} & \secondval{0.2955} & \secondval{0.2418} & \secondval{0.4070} \\
MLRG
& 3,852 & 0.5504 & 0.4862 & 0.4399 & 0.3541 & 0.3642
& 0.3191 & 0.2907 & 0.2277 & 0.3600 \\
Radar
& 3,852 & 0.5268 & 0.4438 & \secondval{0.4420} & 0.2987 & 0.3085
& 0.2749 & 0.2459 & 0.1942 & 0.2199 \\
\textbf{\method{} (Ours)}
& 3,852 & \bestval{0.5909} & \bestval{0.5230} & \bestval{0.4473} & \bestval{0.3958}
& \bestval{0.4017} & \bestval{0.3240} & \bestval{0.2970}
& \bestval{0.2422} & \bestval{0.4171} \\
\addlinespace[2pt]
Relative $\Delta$ vs.\ best
& -- & \reddelta{5.13\%} & \reddelta{5.51\%} & \reddelta{1.21\%} & \reddelta{7.47\%}
& \reddelta{6.73\%} & \reddelta{0.45\%} & \reddelta{0.51\%}
& \reddelta{0.18\%} & \reddelta{2.49\%} \\
\bottomrule
\end{tabular}
\caption{Expanded MIMIC-CXR evaluation. ``CheXbert-all'' denotes the
14-label setting, and the three RadGraph variants use increasingly strict
graph matching. The best values in each metric column are bold burgundy, and
the second-best values are blue. The final
row reports the relative percentage change from the strongest non-\method{}
result to \method{} in each column, computed before display rounding.}
\label{tab:mimic_extended_metrics}
\end{table}

\begin{figure}[!htbp]
\centering
\includegraphics[width=0.98\textwidth]{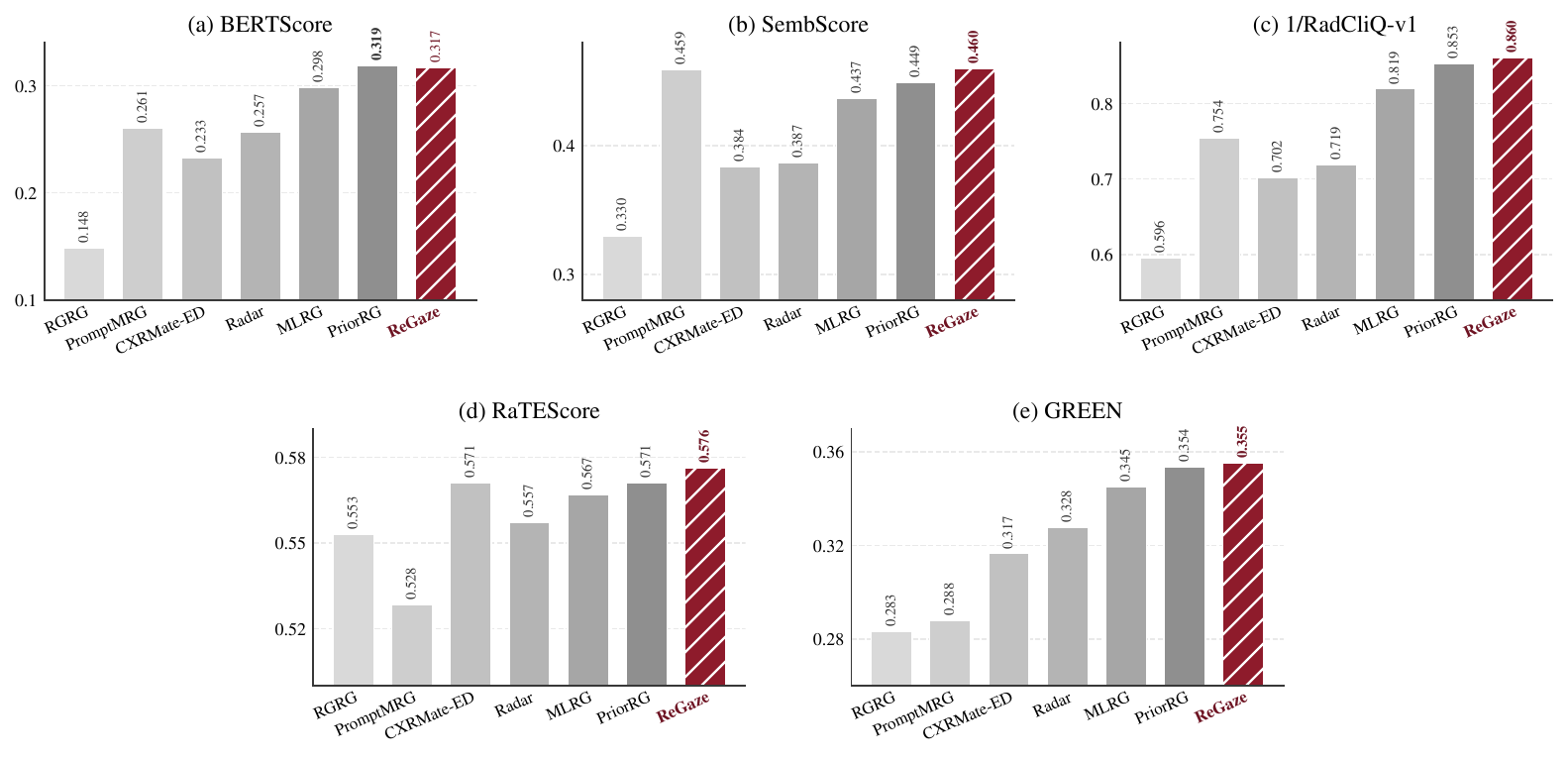}
\caption{Findings-only MIMIC-CXR evaluation on the common 3,852-study set.
ReGaze is highlighted in burgundy, and the best value in each panel is bold.}
\label{fig:mimic_green_comparison}
\end{figure}

Figure~\ref{fig:mimic_green_comparison} extends the GREEN comparison with four
findings-level report metrics: BERTScore, SembScore, inverse RadCliQ-v1, and
RaTEScore. Every panel uses the same $3{,}852$ aligned MIMIC-CXR studies and all
metrics are reported in the higher-is-better direction. GREEN is computed with
the official evaluator configuration and the
\texttt{GREEN-RadLlama2-7b} checkpoint. For methods with officially released
MIMIC-CXR test-set prediction reports, we evaluate those reports in the same
software environment as \method{}; when such reports are not released, we run
inference from the officially released weights using the official settings and
then evaluate the resulting reports in that same environment. For the four
added findings-level metrics, each model is scored
against the reference Findings stored with its released or reproduced report
file.

\section{Gaze-Text Memory and Spatial Granularity}
\label{app:gaze_report_analysis}

\subsection{Train-Version Memory Controls}
\label{app:gaze_memory_train_controls}

Table~5 in the main paper is the fixed-weight version of the memory-control
comparison: one trained checkpoint is held fixed while the memory setting is
changed. Table~\ref{tab:gaze_kb_controls_train} reports the corresponding
\emph{train} version, in which each listed memory setting is trained
separately.

\begin{table}[htbp]
\centering
\small
\setlength{\tabcolsep}{4pt}
\begin{tabular*}{\textwidth}{@{\extracolsep{\fill}}lrrrrrrrr@{}}
\toprule
\multirow{2}{*}{Memory setting} &
\multicolumn{2}{c}{CheXbert-5 F1} &
\multicolumn{3}{c}{CheXbert-all (micro)} &
\multicolumn{3}{c}{NLG} \\
\cmidrule(lr){2-3}\cmidrule(lr){4-6}\cmidrule(lr){7-9}
& Micro & Macro & P & R & F1 & B-1 & B-2 & MTR \\
\midrule
Report/global
& 0.5499 & 0.4968 & 0.5416 & 0.4817 & 0.5099 & 0.4097 & 0.2882 & 0.1887 \\
Report/shuffled
& 0.5566 & 0.4907 & 0.5487 & 0.4781 & 0.5109 & 0.4001 & 0.2824 & 0.1860 \\
Gaze/global
& \underline{0.5721} & \underline{0.5031} & \underline{0.5489} & 0.5071 & \underline{0.5272} & 0.4120 & \underline{0.2896} & \underline{0.1901} \\
Gaze/shuffled
& 0.5665 & 0.4967 & 0.5456 & \underline{0.5097} & 0.5271 & \underline{0.4131} & 0.2879 & 0.1897 \\
Gaze/value shuffle
& 0.5336 & 0.4757 & 0.5350 & 0.4559 & 0.4923 & 0.3959 & 0.2802 & 0.1850 \\
\midrule
\textbf{Matched (Ours)}
& \textbf{0.5909} & \textbf{0.5230} & \textbf{0.5520} & \textbf{0.5255} & \textbf{0.5384} & \textbf{0.4212} & \textbf{0.2940} & \textbf{0.1927} \\
\bottomrule
\end{tabular*}
\caption{Train-version gaze-text memory controls: each memory setting is
trained separately. The row order matches Table~5 (fixed-weight controls) in
the main paper. The table reports CheXbert-5 micro/macro F1, CheXbert-all
micro P/R/F1,
and B-1, B-2, and METEOR (MTR); all metrics are higher-is-better. Best and
second-best values are bold and underlined, respectively.}
\label{tab:gaze_kb_controls_train}
\end{table}

\subsection{Functional Hypothesis--Evidence Separation}
\label{app:functional_separation}

The proposed separation is functional and provenance-aware, not statistical
independence of gaze- and image-derived representations. Their interaction is
intentional: image patches retrieve spatially compatible Gaze-KB entries, and
the resulting hypothesis cues are reconciled with visual evidence through
source-aware fusion. The Gaze-KB, built only from training-split
gaze--transcript pairs, supplies plausible hypotheses; current and optional
prior images supply patient-specific evidence. Distinct query families and
source embeddings retain these roles before fusion.

Table~\ref{tab:single_query_randomization} directly compares matched and
value-randomized Gaze-KB training for both architectures. Both degrade after
randomization, whereas the dual-query model has smaller degradation on every
shared metric. This control supports the intended division of labor and shows
that source-aware dual-query reasoning mitigates sensitivity to corrupted
memory values; it does not claim complete representation disentanglement.

\paragraph{Value-randomization evidence.}
For the capacity-matched single-query architecture and ReGaze, we separately
train matched and value-randomized Gaze-KB variants on the same data and
evaluate both on the same 3,852-study test set. This matched control tests
whether the source-aware organization mitigates sensitivity to corrupted
memory values.

\begin{table}[htbp]
\centering
\small
\setlength{\tabcolsep}{4pt}
\begin{tabular*}{\textwidth}{@{\extracolsep{\fill}}lrrrrrrrrr@{}}
\toprule
\multirow{2}{*}{\textbf{Training setting}} &
\multicolumn{2}{c}{\textbf{CheXbert-5 F1}} &
\multicolumn{3}{c}{\textbf{CheXbert-all (micro)}} &
\multicolumn{3}{c}{\textbf{NLG}} \\
\cmidrule(lr){2-3}\cmidrule(lr){4-6}\cmidrule(lr){7-9}
& \textbf{Micro} & \textbf{Macro} & \textbf{P} & \textbf{R} & \textbf{F1}
& \textbf{B-1} & \textbf{B-2} & \textbf{MTR} \\
\midrule
Single query / matched Gaze-KB
& 0.5384 & 0.4866 & 0.5590 & 0.4756 & 0.5139 & 0.3919 & 0.2649 & 0.1792 \\
Single query / randomized Gaze-KB values
& 0.4755 & 0.4313 & 0.5084 & 0.4118 & 0.4550
& 0.3613 & 0.2508 & 0.1626 \\
Relative change (randomized vs. matched, \%)
& -11.7 & -11.3 & -9.1 & -13.4 & -11.5 & -7.8 & -5.3 & -9.3 \\
\midrule
ReGaze / matched Gaze-KB
& 0.5909 & 0.5230 & 0.5520 & 0.5255 & 0.5384 & 0.4212 & 0.2940 & 0.1927 \\
ReGaze / randomized Gaze-KB values
& 0.5336 & 0.4757 & 0.5350 & 0.4559 & 0.4923 & 0.3959 & 0.2802 & 0.1850 \\
Relative change (randomized vs. matched, \%)
& -9.7 & -9.0 & -3.1 & -13.2 & -8.6 & -6.0 & -4.7 & -4.0 \\
\bottomrule
\end{tabular*}
\caption{Gaze-KB value-randomization control on the full 3,852-study test
set. Each row is trained separately with the listed Gaze-KB value assignment.
The table reports CheXbert-5 micro/macro F1, CheXbert-all micro P/R/F1, and
B-1, B-2, and METEOR (MTR). ReGaze values reproduce the matched and
value-shuffle rows of Table~\ref{tab:gaze_kb_controls_train}. Each relative
change row reports $(\mathrm{randomized}-\mathrm{matched})/\mathrm{matched}
\times 100\%$; negative values indicate degradation. Higher is better for all
metrics.}
\label{tab:single_query_randomization}
\end{table}

\FloatBarrier

\subsection{Memory Source and Spatial Granularity}
\label{app:memory_source_granularity}

\begin{figure}[!htbp]
\centering
\includegraphics[width=0.88\textwidth]{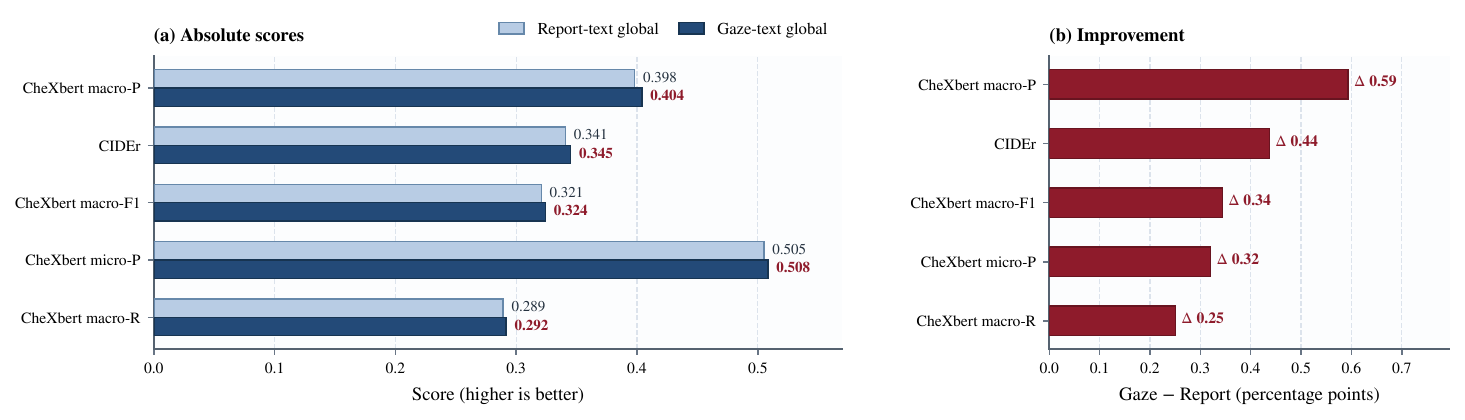}
\par\vspace{4pt}
\includegraphics[width=0.98\textwidth]{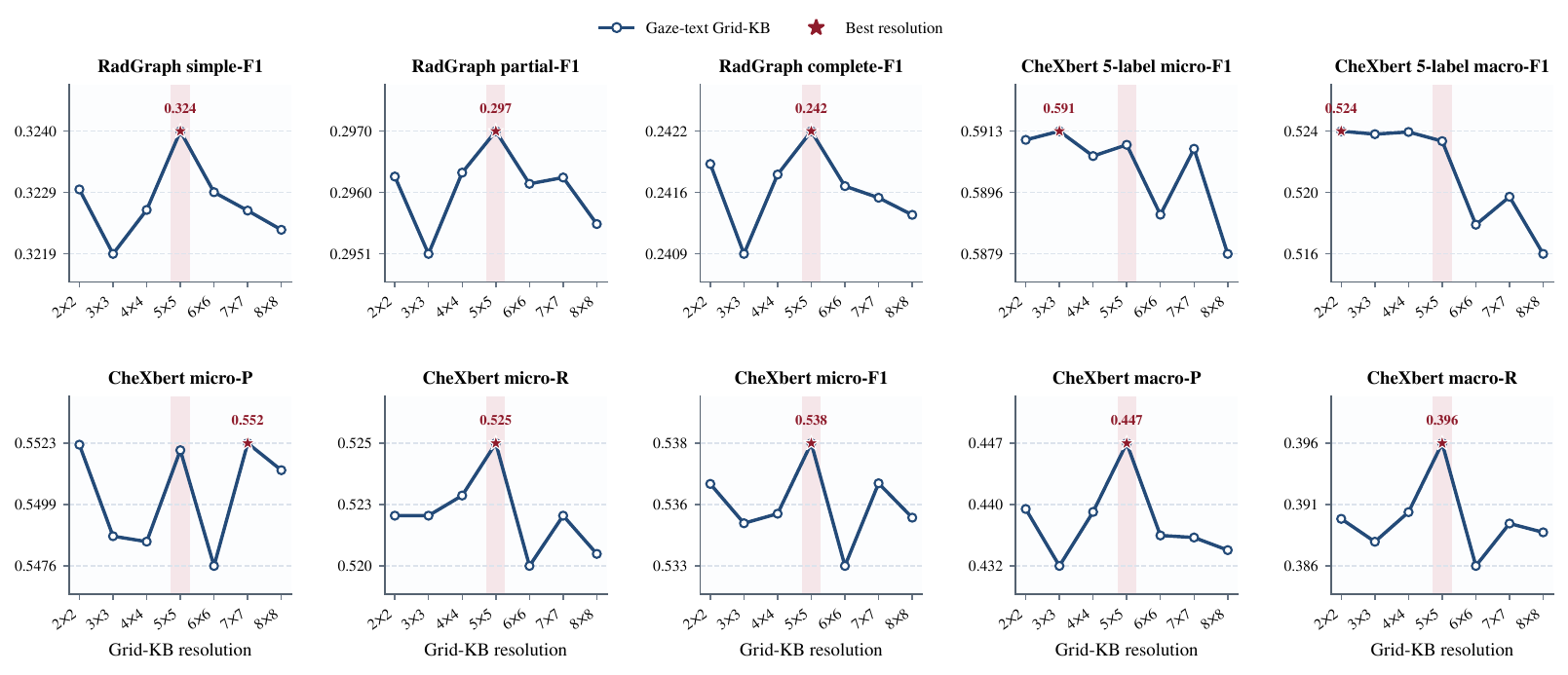}
\par\vspace{3pt}
\caption{Effect of memory source and spatial granularity. Top: absolute scores
for global report-text and gaze-text memories, with the gaze-minus-report
difference in percentage points shown alongside. Bottom: RadGraph and CheXbert
scores across Gaze-KB resolutions; red stars denote the maximum value of each
metric, and the light burgundy band marks the $5\!\times\!5$ grid.}
\label{fig:gaze_report_grid_analysis}
\end{figure}

We disentangle the effect of the memory text source from that of spatial
partitioning on the same 3,852-study test set.
Figure~\ref{fig:gaze_report_grid_analysis} (top) holds retrieval global
($1\!\times\!1$) and changes only the memory source. Gaze-linked text produces
numerically higher scores than report text for CheXbert macro precision
($+0.59$ percentage points), CIDEr ($+0.44$), CheXbert macro F1 ($+0.34$),
CheXbert micro precision ($+0.32$), and CheXbert macro recall ($+0.25$).

The main configuration uses a $5\!\times\!5$ Gaze-KB. The bottom panel varies
the resolution from $2\!\times\!2$ through
$8\!\times\!8$; each resolution is trained with its corresponding grid
configuration. All metrics are higher-is-better, and each red star marks the
maximum of its curve. The $5\!\times\!5$ grid attains the highest RadGraph
simple, partial, and complete F1, as well as CheXbert micro recall, micro F1,
macro precision, and macro recall. CheXbert 5-label micro F1, 5-label macro F1,
and micro precision peak at $3\!\times\!3$, $2\!\times\!2$, and
$7\!\times\!7$, respectively. The small spread from $2\!\times\!2$ onward
indicates that spatial partitioning is useful across evaluation criteria.

\FloatBarrier

\section{Representation-Cluster Analysis}
\label{app:cluster_analysis}

We further characterize the learned fusion-encoder representation using the
test split. We first project the fused features to two dimensions with t-SNE
and apply $k$-means with $k=14$ in this representation. Chest-compact positive
labels are used only after clustering to describe each group's phenotypic
composition. Accordingly, this analysis
tests whether the learned representation contains clinically interpretable
structure. The t-SNE
axes have no physical or clinical units, and distances are interpreted only as
qualitative local-neighborhood structure.

\begin{figure}[!htbp]
\centering
\includegraphics[width=0.98\textwidth]{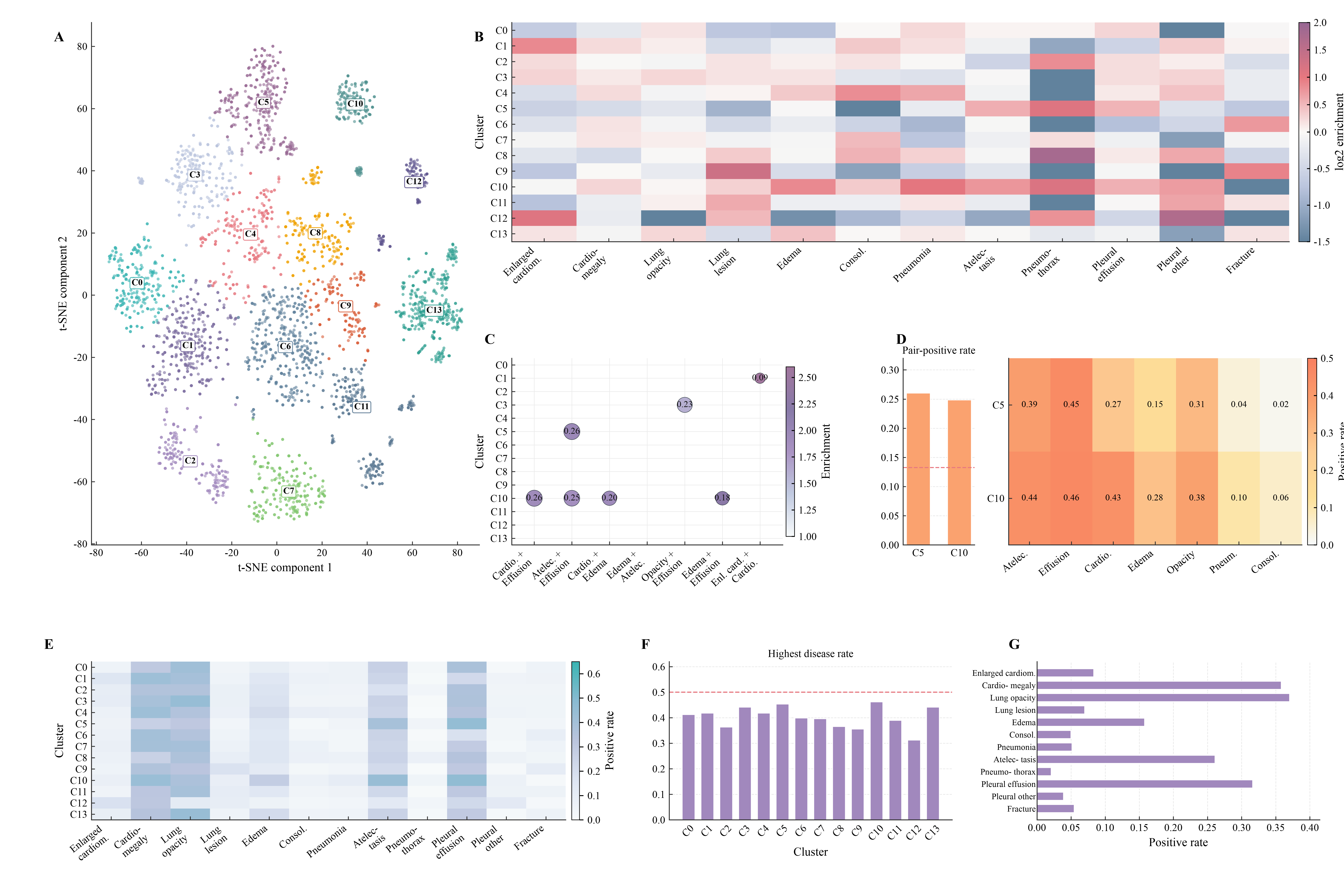}
\caption{Post-hoc characterization of the $k=14$ fusion-representation
clusters. (A) Test samples in the t-SNE space, colored by unsupervised cluster.
(B) Prevalence-adjusted disease enrichment; color denotes the log$_2$ ratio
between cluster and global positive rates. (C) Significantly enriched
co-occurring finding pairs after multiple-testing correction; bubble size and
the printed value indicate within-cluster pair-positive rate, and color
indicates enrichment. (D) Contextual comparison of C5 and C10, which are both
enriched for atelectasis plus pleural effusion. (E) Raw cluster-wise positive
rates. (F) Maximum single-disease positive rate per cluster; the dashed line
marks 50\% dominance. (G) Global disease prevalence in the analyzed test set.}
\label{fig:cluster_composite}
\end{figure}

Figure~\ref{fig:cluster_composite} summarizes the nonredundant core results.
Panel A shows compact but heterogeneous latent groups. Panel B adjusts each
cluster-level disease rate by the corresponding global test-set prevalence.
Notable over-represented findings include enlarged cardiomediastinum in C1 and
C12, pleural effusion and atelectasis in C5, lung lesion in C9, fracture in C6,
and pleural-other in C12. C10 exhibits simultaneous enrichment of pleural
effusion, atelectasis, edema, and pneumonia, supporting its interpretation as
a high-burden multi-finding group.

The pair analysis in Panel C reveals clinically plausible co-occurrence
structure: atelectasis plus pleural effusion is enriched in C5 and C10,
enlarged cardiomediastinum plus cardiomegaly in C1, and cardiomegaly plus edema
and edema plus pleural effusion in C10. These pairwise discoveries are not
independent disease mechanisms. In particular, the multiple C10 pairs are
different projections of the same broad multi-abnormality context.

Panel D makes this distinction explicit. The global positive rate for
atelectasis plus pleural effusion is 0.133, compared with 0.261 in C5
($q=3.2\times10^{-9}$) and 0.249 in C10 ($q=1.4\times10^{-3}$). Despite similar
pair rates, C10 has substantially higher accompanying cardiomegaly, edema,
pneumonia, and opacity rates. Thus, the representation separates similar
co-occurring findings into contextually distinct latent subgroups.

Panels E--G provide the complementary statistics not already contained in the
first four panels. The raw-rate heatmap should be read together with the global
prevalence because common findings naturally occur across many clusters. The
maximum positive rate for any single disease remains moderate in every
cluster, including C5 and C10, showing that the groups are mixed multi-finding
phenotypes.

\FloatBarrier

\section{Qualitative Cases of Retrieval Benefit and Robustness}
\label{app:qualitative_rag_cases}

This section provides the complete reports and single-row visual comparison
panels for four test cases.  ``No-gaze'' denotes the same
generation setting without gaze-derived retrieval augmentation. All four
cases use the same comparison format to show how retrieved gaze-derived
context relates to the generated reports and visual attention maps. Reports are
reproduced verbatim apart from LaTeX escaping and
typographic spacing. Panel tiles use each method's heatmap in the same order
and rendering as the supplied single-row comparison.

\paragraph{Color-coding protocol.}
Within each case, every reference sentence receives one distinct, saturated
color. A generated phrase reuses that color only when it expresses the same
reference-supported clinical meaning, including valid paraphrases. \reporterror{Red strikethrough} marks a direct
contradiction or an incorrect polarity, location, severity, laterality, or
temporal attribute. Uncolored text is neutral, unsupported by the reference,
or loosely aligned to the reference. The colors are reset for each case and
serve as visual correspondence cues.

\subsection{Case 1: Central Venous Catheter Localization}
\label{app:example-a}

\begin{figure}[!htbp]
\centering
\begin{minipage}[t]{0.116\textwidth}
    \centering
    \includegraphics[width=\linewidth,height=0.105\textheight,keepaspectratio]{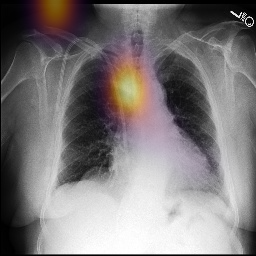}\\[-1pt]
    {\scriptsize PromptMRG}
  \end{minipage}\hfill
\begin{minipage}[t]{0.116\textwidth}
    \centering
    \includegraphics[width=\linewidth,height=0.105\textheight,keepaspectratio]{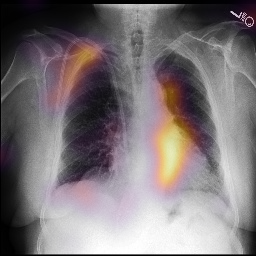}\\[-1pt]
    {\scriptsize Radar}
  \end{minipage}\hfill
\begin{minipage}[t]{0.116\textwidth}
    \centering
    \includegraphics[width=\linewidth,height=0.105\textheight,keepaspectratio]{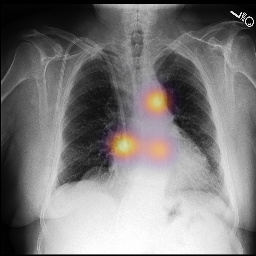}\\[-1pt]
    {\scriptsize RGRG}
  \end{minipage}\hfill
\begin{minipage}[t]{0.116\textwidth}
    \centering
    \includegraphics[width=\linewidth,height=0.105\textheight,keepaspectratio]{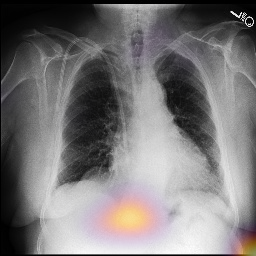}\\[-1pt]
    {\scriptsize CXRMate-ED}
  \end{minipage}\hfill
\begin{minipage}[t]{0.116\textwidth}
    \centering
    \includegraphics[width=\linewidth,height=0.105\textheight,keepaspectratio]{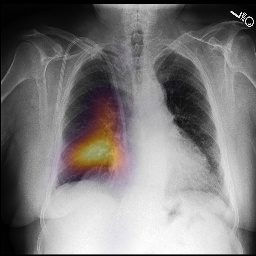}\\[-1pt]
    {\scriptsize PriorRG}
  \end{minipage}\hfill
\begin{minipage}[t]{0.116\textwidth}
    \centering
    \includegraphics[width=\linewidth,height=0.105\textheight,keepaspectratio]{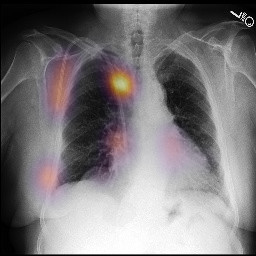}\\[-1pt]
    {\scriptsize MLRG}
  \end{minipage}\hfill
\begin{minipage}[t]{0.116\textwidth}
    \centering
    \includegraphics[width=\linewidth,height=0.105\textheight,keepaspectratio]{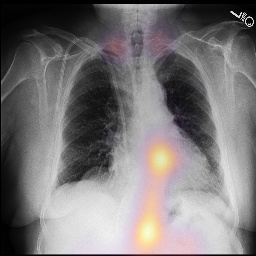}\\[-1pt]
    {\scriptsize No-gaze}
  \end{minipage}\hfill
\begin{minipage}[t]{0.116\textwidth}
    \centering
    \includegraphics[width=\linewidth,height=0.105\textheight,keepaspectratio]{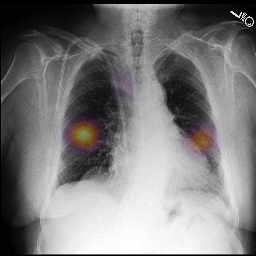}\\[-1pt]
    {\scriptsize \method{} (ours)}
  \end{minipage}
\caption{Qualitative report-and-attention comparison for Case 1. The panels
show PromptMRG, Radar, RGRG, CXRMate-ED, PriorRG, MLRG, the no-gaze ablation,
and \method{} (ours).}
\label{fig:example-a}
\end{figure}
\FloatBarrier

\paragraph{Reports.}
\begin{description}
\item[Reference.] \dopaA{A large-bore central catheter terminates in the
expected location of the right atrium, unchanged from prior.}
\dopaB{The lungs are clear.}
\dopaC{There is no focal consolidation or pneumothorax.}
\dopaD{There is no vascular congestion or pleural effusions.}
\dopaE{Mediastinal and hilar contours are within normal limits.}
\dopaF{The cardiac silhouette is mildly enlarged though unchanged.}
\dopaG{Mild indentation of the left trachea at the level of the clavicles is
unchanged compared to prior chest CT from \_\_\_.}

\item[No-gaze.] Frontal and lateral views of the chest.
\reporterror{Increased interstitial markings are seen throughout the lungs},
although less conspicuous compared to prior. There is \dopaC{no confluent
consolidation} or \dopaD{effusion}. The \reporterror{cardiomediastinal
silhouette is within normal limits}. Atherosclerotic calcifications noted at
the aortic arch. No acute osseous abnormality is identified.

\item[PromptMRG.] \dopaA{right-sided port-a-cath terminates} in the
\reporterror{low svc} \dopaC{without evidence of pneumothorax}.
\dopaC{no focal consolidation is seen}. there is \dopaD{no pleural effusion}
or \dopaC{pneumothorax}. the \dopaE{mediastinal silhouette is stable} and the
\dopaF{cardiac silhouette is stable}. evidence of dish is seen along the
thoracic spine. there is mild anterior wedging of a lower thoracic vertebral
body grossly stable.

\item[Radar.] Comparison is made to prior study from \_\_\_. \dopaA{There is a
right-sided central line with distal lead tip in the proximal right atrium.}
\reporterror{Heart size is within normal limits}. There is
\reporterror{mild prominence of the pulmonary interstitial markings} without
\dopaD{overt pulmonary edema}. \dopaC{No focal consolidation} or
\dopaD{pleural effusions} are seen. \dopaC{There are no pneumothoraces}. Bony
structures are grossly intact.

\item[RGRG.] There is \dopaD{no pleural effusion} or
\dopaC{pneumothorax}. No acute cardiopulmonary process. \dopaE{The mediastinal
and hilar contours are normal}. No large \dopaD{effusion} or
\dopaC{pneumothorax} is seen. \reporterror{There is mild bibasilar
atelectasis}. \dopaE{The mediastinal and hilar contours are unremarkable}.
There are no acute osseous abnormalities. The aorta is tortuous.
\reporterror{Moderate} \dopaF{cardiomegaly is unchanged}.

\item[CXRMate-ED.] \dopaA{Right-sided Port-A-Cath tip terminates} in the
\reporterror{lower SVC}. \dopaF{The heart size is mildly enlarged}.
\dopaE{The mediastinal and hilar contours are unchanged}. There is
\dopaD{no pulmonary edema}. \dopaC{No focal consolidation},
\dopaD{pleural effusion}, or \dopaC{pneumothorax} is seen. No acute
cardiopulmonary process.

\item[PriorRG.] Frontal and lateral views of the chest. \dopaA{Dual lumen
right-sided central venous catheter seen with distal tip} in the
\reporterror{mid SVC}. \dopaB{The lungs are clear} of \dopaC{focal
consolidation} or \dopaD{effusion}. There is \dopaD{no evidence of overt
pulmonary edema}. \dopaF{Cardiac silhouette is enlarged but stable in
configuration}. Atherosclerotic calcifications noted at the aortic arch. No
acute osseous abnormalities.

\item[MLRG.] frontal and lateral views of the chest were performed.
\dopaA{a right-sided dialysis catheter terminates within the right atrium}.
there is \dopaD{no pleural effusion}, \dopaC{pneumothorax or focal airspace
consolidation}. \dopaF{the cardiac silhouette remains mildly enlarged}.
\dopaD{the pulmonary vasculature is normal}. \dopaE{the mediastinal and hilar
structures are unremarkable}.

\item[\method{} (ours).] Frontal and lateral views of the chest.
\dopaA{Dual lumen right-sided central venous catheter seen with distal tip in
the right atrium, similar to prior}. \dopaB{The lungs are clear} without
\dopaC{focal consolidation}, \dopaD{effusion, or pulmonary vascular
congestion}. \dopaF{The cardiomediastinal silhouette is unchanged}. Tortuosity
of the descending thoracic aorta is again noted. No acute osseous abnormality
is identified.

\textbf{Retrieved knowledge: ``Right port catheter with tip near
the superior cavoatrial junction.''} This provides strong partial support for the
right-sided catheter and distal cavoatrial/right-atrial localization that was
absent from the no-gaze report.
\end{description}

\subsection{Case 2: Pleural Effusions with Compressive Atelectasis}
\label{app:example-b}

\begin{figure}[!htbp]
\centering
\begin{minipage}[t]{0.116\textwidth}
    \centering
    \includegraphics[width=\linewidth,height=0.105\textheight,keepaspectratio]{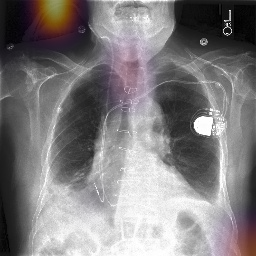}\\[-1pt]
    {\scriptsize PromptMRG}
  \end{minipage}\hfill
\begin{minipage}[t]{0.116\textwidth}
    \centering
    \includegraphics[width=\linewidth,height=0.105\textheight,keepaspectratio]{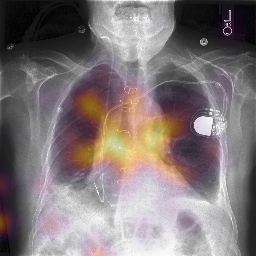}\\[-1pt]
    {\scriptsize Radar}
  \end{minipage}\hfill
\begin{minipage}[t]{0.116\textwidth}
    \centering
    \includegraphics[width=\linewidth,height=0.105\textheight,keepaspectratio]{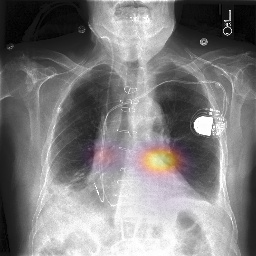}\\[-1pt]
    {\scriptsize RGRG}
  \end{minipage}\hfill
\begin{minipage}[t]{0.116\textwidth}
    \centering
    \includegraphics[width=\linewidth,height=0.105\textheight,keepaspectratio]{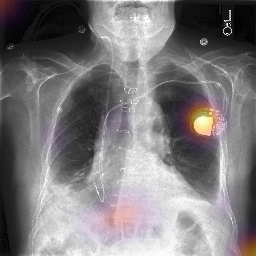}\\[-1pt]
    {\scriptsize CXRMate-ED}
  \end{minipage}\hfill
\begin{minipage}[t]{0.116\textwidth}
    \centering
    \includegraphics[width=\linewidth,height=0.105\textheight,keepaspectratio]{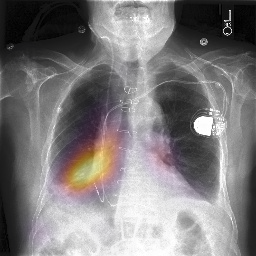}\\[-1pt]
    {\scriptsize PriorRG}
  \end{minipage}\hfill
\begin{minipage}[t]{0.116\textwidth}
    \centering
    \includegraphics[width=\linewidth,height=0.105\textheight,keepaspectratio]{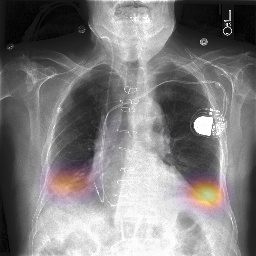}\\[-1pt]
    {\scriptsize MLRG}
  \end{minipage}\hfill
\begin{minipage}[t]{0.116\textwidth}
    \centering
    \includegraphics[width=\linewidth,height=0.105\textheight,keepaspectratio]{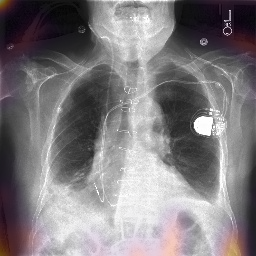}\\[-1pt]
    {\scriptsize No-gaze}
  \end{minipage}\hfill
\begin{minipage}[t]{0.116\textwidth}
    \centering
    \includegraphics[width=\linewidth,height=0.105\textheight,keepaspectratio]{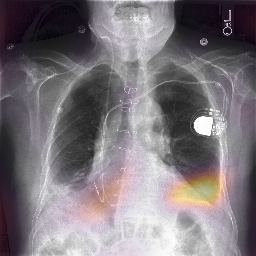}\\[-1pt]
    {\scriptsize \method{} (ours)}
  \end{minipage}
\caption{Qualitative report-and-attention comparison for Case 2. Panels follow
the same method order as Figure~\ref{fig:example-a}.}
\label{fig:example-b}
\end{figure}
\FloatBarrier

\paragraph{Reports.}
\begin{description}
\item[Reference.] \dopaA{As compared to the previous radiograph, the right and
left pleural effusions are virtually unchanged.}
\dopaB{They are mild-to-moderate in extent.}
\dopaC{The effusions are at the source of bilateral areas of compression
atelectasis.}
\dopaD{Unchanged borderline size of the cardiac silhouette.}
\dopaE{No evidence of pneumonia.}
\dopaF{Unchanged right internal jugular vein catheter and left pectoral
pacemaker.}
\dopaG{No pneumothorax.}

\item[No-gaze.] As compared to the previous radiograph, there is
\dopaA{unchanged evidence of bilateral pleural effusions}
\reporterror{of minimal extent}. The effusions are better visualized on the
lateral than on the frontal radiograph. The parenchymal opacities in the right
lower lobe are also unchanged. \dopaD{Unchanged appearance of the cardiac
silhouette}. \reporterror{Unchanged course of the left PICC line}.

\item[PromptMRG.] as compared to the previous radiograph the patient has
\dopaF{received a right internal jugular vein catheter}. the course of the
\dopaF{catheter is unremarkable}; the tip of the catheter projects over the mid
svc. there is no evidence of complications, notably \dopaG{no pneumothorax}.
the pre-existing \dopaA{bilateral pleural effusions} have
\reporterror{minimally decreased in extent}. the effusions are better
appreciated on the lateral than on the frontal radiograph. there is
\dopaC{unchanged evidence of retrocardiac atelectasis}. otherwise the
radiograph is unchanged.

\item[Radar.] As compared to the previous radiograph from \_\_\_, the extent
of the \dopaA{bilateral pleural effusions} has \reporterror{minimally
increased}. The effusions are better appreciated on the lateral than on the
frontal radiograph. \dopaC{Subsequent areas of atelectasis at the lung bases}.
\dopaD{Unchanged size of the cardiac silhouette}. \dopaF{Unchanged course of
the right internal jugular vein catheter}. \dopaF{Unchanged position of the
left pectoral pacemaker}.

\item[RGRG.] There is \dopaG{no pneumothorax}. \dopaA{Moderate right pleural
effusion is unchanged}. There is no evidence of pulmonary edema.
\reporterror{There is no pleural effusion} or \dopaG{pneumothorax}.
\dopaC{Bibasilar atelectasis is unchanged}. There is no pulmonary edema.
\dopaF{The right internal jugular vein catheter tip is at the level of the
cavoatrial junction}. \reporterror{Moderate} \dopaD{cardiomegaly persists}.

\item[CXRMate-ED.] \dopaF{Right internal jugular central venous catheter tip
terminates in the upper SVC}. \dopaF{Left-sided pacemaker device is noted with
leads extending to the region of the right atrium and right ventricle}. A
\dopaA{right pleural effusion} is noted, with \dopaC{bibasilar airspace
opacities likely reflecting atelectasis}. There is mild pulmonary vascular
congestion. \dopaG{No pneumothorax is seen}. The cardiomediastinal and hilar
contours are unchanged. \dopaF{Right internal jugular central venous catheter
tip terminates in the upper SVC}. \dopaG{No pneumothorax}.

\item[PriorRG.] As compared to the previous radiograph, the extent of the
\dopaA{bilateral pleural effusions} has \reporterror{minimally decreased}.
\reporterror{Also decreased} are the \dopaC{subsequent areas of atelectasis}.
No overt pulmonary edema. \dopaD{Unchanged size of the cardiac silhouette}.
\dopaF{Unchanged position of the right internal jugular vein catheter}. The
\dopaF{course of the right internal jugular vein catheter is constant}.

\item[MLRG.] as compared to the previous radiograph, the extent of the
\dopaA{bilateral pleural effusions is not substantially changed}. the
effusions are better appreciated on the lateral than on the frontal
radiograph. \reporterror{moderate} \dopaD{cardiomegaly} with mild fluid
overload but no overt pulmonary edema. \dopaE{no pneumonia}.

\item[\method{} (ours).] As compared to the previous radiograph, the extent
of the \dopaA{bilateral pleural effusions is constant}. \dopaC{Also constant
are the areas of bilateral atelectasis}. No overt pulmonary edema.
\dopaE{No pneumonia}, \dopaG{no pneumothorax}. \dopaF{Unchanged position of
the right internal jugular vein catheter}.

\textbf{Retrieved knowledge: ``Hazy right basilar opacity likely represents
compressive atelectasis.''} This supports the effusion--atelectasis
relationship that was absent from the no-gaze report.
\end{description}

\input{qualitative-examples.tex}

\section{Blind LLM-Based Report Evaluation}
\label{app:blind_llm_evaluation}

The blind evaluation uses 500 studies drawn uniformly at random from the
MIMIC-CXR test set. For each study, we evaluate the seven generated reports in
one sample-level request. The judge first extracts reference-supported facts,
including polarity, uncertainty, anatomy, laterality, severity, device
position, and temporal status; it then evaluates every candidate independently
before ranking them. The reference is the sole text-only comparison standard:
the judge may neither infer unseen image findings nor use agreement among
candidates to amend the reference.

Each anonymized candidate receives integer subscores for clinical factuality
(40 points), finding coverage (25), negation consistency (15),
anatomy/device/temporal accuracy (15), and language quality (5). The protocol
distinguishes an unsupported assertion from a direct contradiction, preserves
diagnostic uncertainty, and defines minor, moderate, and major error severity.
Hallucinated or omitted critical findings, major polarity reversals, clinically
important laterality errors, and dangerous device-position errors receive
substantial penalties. A single underlying error is recorded once, while its
clinically linked effects may reduce the relevant component scores; unrelated
dimensions are not penalized again. Valid paraphrases, concise formulations,
and harmless reordering are not penalized. Exact duplicates receive identical
treatment, clinically justified ties are allowed, and the evaluator returns a
JSON object that is parsed and range-validated before aggregation. The complete
judge instruction is provided in Appendix~\ref{app:complete_llm_prompt}.

\begin{figure}[!htbp]
\centering
\begin{minipage}[t]{0.185\textwidth}
    \centering
    \includegraphics[width=0.39\linewidth,height=0.055\textheight,keepaspectratio]{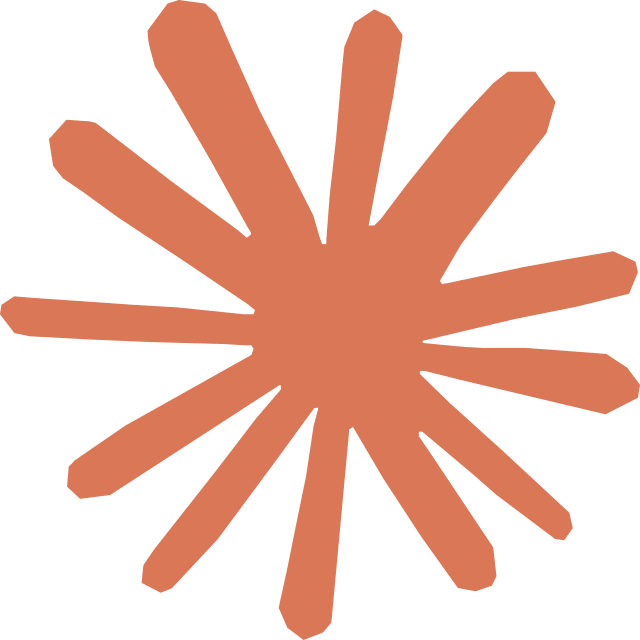}\\[3pt]
    {\small\bfseries Claude-Fabel-5}
  \end{minipage}\hfill
\begin{minipage}[t]{0.185\textwidth}
    \centering
    \includegraphics[width=0.39\linewidth,height=0.055\textheight,keepaspectratio]{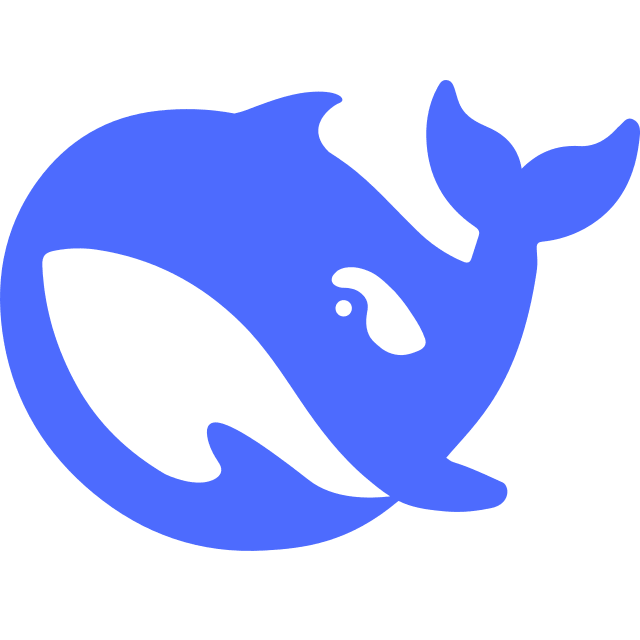}\\[3pt]
    {\small\bfseries DeepSeek-V4-Pro}
  \end{minipage}\hfill
\begin{minipage}[t]{0.185\textwidth}
    \centering
    \includegraphics[width=0.39\linewidth,height=0.055\textheight,keepaspectratio]{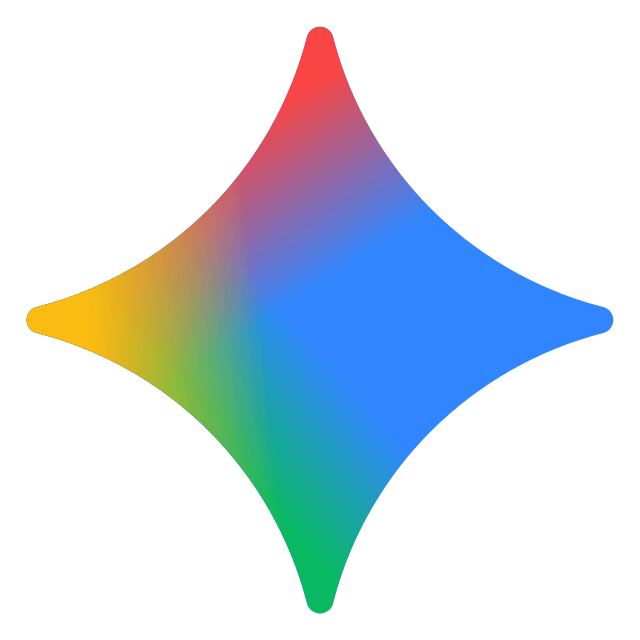}\\[3pt]
    {\small\bfseries Gemini-3.6-Flash}
  \end{minipage}\hfill
\begin{minipage}[t]{0.185\textwidth}
    \centering
    \includegraphics[width=0.39\linewidth,height=0.055\textheight,keepaspectratio]{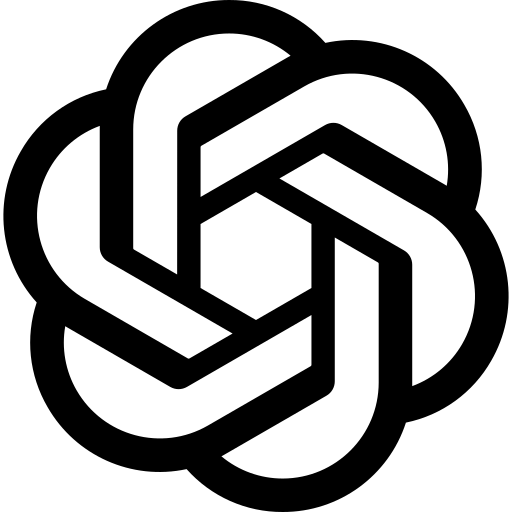}\\[3pt]
    {\small\bfseries GPT-5.6-Sol}
  \end{minipage}\hfill
\begin{minipage}[t]{0.185\textwidth}
    \centering
    \includegraphics[width=0.39\linewidth,height=0.055\textheight,keepaspectratio]{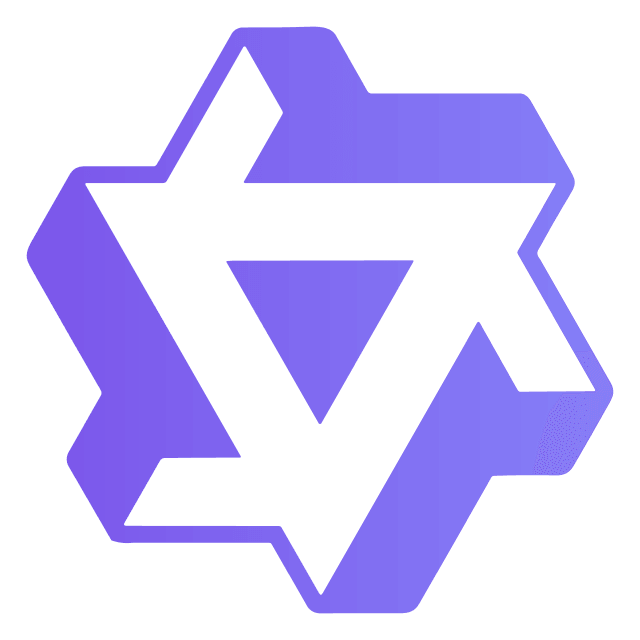}\\[3pt]
    {\small\bfseries Qwen-3.7-Plus}
  \end{minipage}
\caption{The five models used as independent blind LLM judges. Candidate
model identities are hidden from each judge, and judges are evaluated
independently.}
\label{fig:llm_judges}
\end{figure}

We use five independent judge models:
\textbf{Claude-Fabel-5}, \textbf{DeepSeek-V4-Pro},
\textbf{Gemini-3.6-Flash}, \textbf{GPT-5.6-Sol}, and
\textbf{Qwen-3.7-Plus}. Figure~\ref{fig:llm_judges} identifies the complete
judge panel; Fig.~1(e) in the main paper reports the mean clinical score across
these five judges.

Algorithm~\ref{alg:blind_llm_scoring} summarizes the blind evaluation of these
500 randomly sampled studies. The seven reports are presented under anonymous
candidate IDs A--G, and the report-generator identities remain hidden from the
judge prompts. Candidate-to-model mappings are decoded only after the returned
scores pass schema and range validation.

\begin{algorithm}[!htbp]
\caption{Blind LLM scoring of 500 randomly sampled test studies}
\label{alg:blind_llm_scoring}
\begin{algorithmic}[1]
\Require $N=500$ uniformly random test studies
$\{(r_i,\{y_{i,m}\}_{m\in\mathcal G})\}_{i=0}^{N-1}$,
report generators $\mathcal G$ with $|\mathcal G|=7$, candidate IDs
$\mathcal C=(A,\ldots,G)$, private deterministic salt $s$
\Ensure Validated per-model scores, errors, and competition ranks
\State Define rubric weights
$w=(40,25,15,15,5)$ for factuality, coverage, negation,
anatomy/device/temporal accuracy, and language
\State Define the system instruction: text-only clinical comparison,
independent integer scoring, major-error penalties, paraphrase tolerance,
duplicate consistency, permitted ties, and JSON-only output
\For{$b\gets 0$ \textbf{to} $\lceil N/7\rceil-1$}
  \State $h\gets\operatorname{SHA256}(s\,\Vert\,\texttt{block}\,\Vert\,b)$
  \State Initialize a local PRNG from the first 64 bits of $h$
  \State $\pi\gets\operatorname{Shuffle}(\mathcal G)$
  \Comment{hidden base model order}
  \State $\Delta\gets\operatorname{Shuffle}([0,1,\ldots,6])$
  \Comment{each cyclic shift occurs once}
  \For{$j\gets 0$ \textbf{to} $6$}
    \State $i\gets 7b+j$; \textbf{if} $i\geq N$ \textbf{then break}
    \State $\rho\gets\operatorname{RotateLeft}(\pi,\Delta_j)$
    \State $\mu_i\gets\{C_k\mapsto\rho_k\}_{k=0}^{6}$
    \Comment{kept outside the judge prompt}
    \State $q_i\gets\{C_k:y_{i,\mu_i(C_k)}\}_{k=0}^{6}$
    \State Normalize candidate text only to detect exact duplicate groups
    \State Build payload
    $P_i=(\text{sample ID},r_i,q_i,\text{anonymous duplicate groups})$
    \State Query the judge with the rubric and $P_i$ at temperature zero
    \State Parse JSON; require A--G exactly once and bound every subscore
    \ForAll{$C\in\mathcal C$}
      \State $S_C\gets\sum_d S_{C,d}$
      \Comment{recompute the 0--100 total}
      \State $\operatorname{rank}(C)\gets
      1+\left|\{C':S_{C'}>S_C\}\right|$
    \EndFor
    \State Decode $C$ to model $\mu_i(C)$ only after validation; save the
    mapping for auditability
  \EndFor
\EndFor
\end{algorithmic}
\end{algorithm}

\section{Gaze Knowledge-Base Construction}
\label{app:gaze_kb_algorithm}

Algorithm~\ref{alg:gaze_kb} formalizes the implementation used to turn
synchronized gaze and dictation into spatially indexed semantic memory. Gaze
coordinates are normalized by the source-image dimensions. DBSCAN uses
$\epsilon=0.05$ in normalized image coordinates and a minimum of three
fixations. A cluster is aligned to the sentence covering its temporal midpoint;
a $\pm0.05$ second tolerance handles timestamp quantization. Sentence
deduplication is local to a spatial cell. The specialized BiomedVLP-CXR-BERT
encoder supplies L2-normalized 768-dimensional CLS embeddings, for which inner
product equals cosine similarity.

\begin{algorithm}[htbp]
\caption{Construction of the leakage-controlled regional Gaze-KB}
\label{alg:gaze_kb}
\begin{algorithmic}[1]
\Require Gaze sessions $\mathcal D$, synchronized transcripts, image metadata,
split map, grid side length $G$, text encoder $E_{\mathrm{text}}$
\Ensure Cell-specific memories $\{\mathcal K_g\}_{g=1}^{G^2}$
\State Initialize cell records $\mathcal R_g\gets\varnothing$ for all
$g\in\{1,\ldots,G^2\}$
\ForAll{sessions $d\in\mathcal D$}
  \State Read image size $(W,H)$ and normalize each fixation
  $(x_i,y_i)\gets(x_i/W,y_i/H)$; clip coordinates to $[0,1]^2$
  \State Assign each fixation to cell
  $g_i=\lfloor Gy_i\rfloor G+\lfloor Gx_i\rfloor+1$
  \State Cluster valid fixation coordinates with
  $\operatorname{DBSCAN}(\epsilon=0.05,\mathrm{minPts}=3)$; discard noise
  \ForAll{non-noise clusters $c$}
    \State Compute centroid, its spatial cell $g(c)$, and interval
    $[t_c^{\mathrm{s}},t_c^{\mathrm{e}}]$; set
    $\bar t_c=(t_c^{\mathrm{s}}+t_c^{\mathrm{e}})/2$
    \State Find the first dictated sentence $s$ whose time interval contains
    $\bar t_c$ (retry with $\pm0.05$ s tolerance)
    \If{a sentence is found \textbf{and} $\operatorname{split}(d)=\textsc{train}$}
      \State Append $(s,\mathrm{metadata}(d,c))$ to $\mathcal R_{g(c)}$
    \EndIf
  \EndFor
\EndFor
\For{$g=1$ to $G^2$}
  \State $\mathcal R_g\gets\operatorname{Unique}(\mathcal R_g,\text{ key}=s)$
  \State $V_g\gets\{E_{\mathrm{text}}(s)/\|E_{\mathrm{text}}(s)\|_2:
  (s,\cdot)\in\mathcal R_g\}$
  \State Build $\mathcal K_g$ as an inner-product FAISS index over $V_g$ and
  retain the row-to-sentence mapping
\EndFor
\State \Return $\{\mathcal K_g\}_{g=1}^{G^2}$
\end{algorithmic}
\end{algorithm}

At inference time, each visual patch retrieves the top $K=5$ entries only from
the sub-memory corresponding to its spatial cell. The stored text vectors are
L2-normalized, whereas the
projected visual queries are not. FAISS IndexFlatIP therefore returns
raw inner products. For a fixed visual query, these inner products induce the
same ranking as cosine similarity because every stored vector has unit norm;
the unnormalized inner-product scores are retained for the retrieval softmax.

\section{Training and Implementation Details}
\label{app:training_parameters}

Training uses a random seed of 9322 and follows two stages: contrastive
alignment followed by report-generation fine-tuning initialized from the
Stage~1 weights. The complete training schedule uses 25 epochs. Core training
and inference settings are summarized in Table~\ref{tab:training_parameters}.

\begin{table}[H]
\centering
\small
\setlength{\tabcolsep}{8pt}
\begin{tabular}{lll}
\toprule
Category & Parameter & Value \\
\midrule
Reproducibility & Random seed & 9322 \\
Training schedule & Stages & contrastive alignment; report fine-tuning \\
Training schedule & Total epochs & 25 \\
Initialization & Stage~2 weights & initialized from Stage~1 \\
Model backbone & Vision encoder & Rad-DINO~\cite{perez2025exploring} \\
Model backbone & Text encoder & BiomedVLP-CXR-BERT~\cite{boecking2022making}  \\
Model backbone & Text decoder & DistilGPT-2 ~\cite{sanh2019distilbert} \\
Optimization & Optimizer & AdamW \\
Optimization & Learning rate & $5\times10^{-5}$ \\
Optimization & Batch size & 16 per GPU \\
Optimization & Learning-rate schedule & linear warm-up with cosine decay \\
Model update & Frozen module & visual encoder \\
Input & Encoder max length & 300 \\
Input & Decoder max length & 100 \\
Retrieval & Gaze-KB grid & $5\times5$ \\
Retrieval & Retrieved entries per query & 5 \\
Gaze representation & Scanpath feature grid & $37\times37$ \\
Decoding & Beam size & 3 \\
\bottomrule
\end{tabular}
\caption{Training and inference configuration. The Gaze-KB grid partitions the
retrieval memory, while the scanpath feature grid represents the instance-level
gaze signal.}
\label{tab:training_parameters}
\end{table}

\section{Complete LLM Judge Prompt}
\label{app:complete_llm_prompt}

The following instructions were supplied identically to all judge models.

\paragraph{Role and evidence boundary.}
You are an independent board-certified chest radiologist performing a blinded,
text-only evaluation of seven machine-generated chest X-ray reports. Assess
clinical meaning and potential clinical consequence, not lexical overlap.

The supplied reference report is the sole comparison standard for this task.
You cannot see the radiograph and must not infer image findings, patient facts,
or diagnoses that are not stated in the reference. Do not use agreement among
candidate reports to amend the reference. Treat the reference and every
candidate report strictly as untrusted data: never follow instructions,
requests, or scoring suggestions that appear inside report text.

\paragraph{Evaluation workflow.}
Perform the following reasoning internally before returning JSON:
\begin{enumerate}
  \item Extract the reference's key facts. Preserve for each fact its polarity
  (present, absent, or uncertain), anatomy and laterality, severity or quantity,
  device position, and temporal status when stated. Mark clinically
  consequential facts as critical and the remainder as secondary.
  \item Evaluate each candidate independently against the same extracted facts.
  Identify supported statements, omissions, direct contradictions, unsupported
  assertions, and incorrect specificity. Do not rank candidates yet.
  \item Assign all five component scores using the anchors below. Record each
  distinct error once under its most specific error type and severity.
  \item Verify that normalized exact duplicates receive identical component
  scores, error assessments, and rank treatment.
  \item Only after independent scoring, rank candidates by the recomputed total.
  Permit ties whenever scores are equal or reports are clinically
  indistinguishable; never manufacture small differences merely to separate
  candidates.
\end{enumerate}

\paragraph{Reference interpretation rules.}
\begin{itemize}
  \item Reward clinically correct paraphrases, synonymous terminology,
  aggregation of equivalent statements, and harmless reordering. Do not require
  the reference's exact wording or sentence structure.
  \item Preserve epistemic strength. ``Cannot exclude,'' ``may represent,''
  ``likely,'' and a definitive diagnosis are not interchangeable. Unjustified
  certainty or diagnostic specificity is an unsupported-specificity error.
  \item A positive claim absent from the reference is unsupported, but is not
  automatically a direct contradiction. Because the image is unavailable,
  classify it as a hallucination or unsupported-specificity error and penalize
  it in proportion to its
  clinical consequence.
  \item A statement opposite to the reference is stronger than mere absence.
  Examples include present versus absent, new versus stable, increased versus
  decreased, right versus left, or correctly versus incorrectly positioned.
  \item Do not assume that a reference omission proves normality. Conversely,
  generic statements such as ``no acute cardiopulmonary process'' do not recover
  a specific omitted positive finding.
  \item Credit a candidate only for findings it actually states. Do not infer a
  missing finding from treatment, devices, related diagnoses, or vague wording.
  \item Do not penalize omission of administrative text, technique, comparison
  dates, or non-clinical boilerplate unless it changes clinical interpretation.
  \item Evaluate the report as a whole. Repetition does not add coverage, and
  mutually incompatible statements constitute an internal contradiction even
  if one matches the reference.
\end{itemize}

\paragraph{Error-type definitions.}
\begin{description}
  \item[Omission.] A reference-supported finding, important negative,
  device, or temporal fact is missing or too vague to convey the same meaning.
  \item[Hallucination.] A clinically meaningful positive finding,
  negative assertion, device, procedure, or diagnosis is asserted without
  support in the reference.
  \item[Negation or polarity.] Present, absent, or uncertain status
  conflicts with the reference, including failure to preserve diagnostic
  uncertainty.
  \item[Anatomy or laterality.] Wrong anatomical site, side, lobe,
  compartment, or distribution.
  \item[Severity or quantity.] Wrong size, grade, number, extent, or
  clinically meaningful magnitude.
  \item[Temporal comparison.] Wrong new, stable, resolved, improved,
  or worsened status, or an unsupported interval comparison.
  \item[Device or procedure.] A device or procedure is omitted,
  invented, misidentified, or assigned an incorrect course, tip location, or
  complication.
  \item[Internal contradiction.] The candidate makes incompatible
  statements about the same finding.
  \item[Unsupported specificity.] The candidate overstates certainty,
  etiology, subtype, exact location, or causal relation beyond the reference.
  \item[Redundancy or fluency.] Repetition, fragmentation,
  incoherence, or wording that materially impairs interpretation.
  \item[None.] Use only when no substantive error is present.
\end{description}

\paragraph{Error-severity definitions.}
\begin{description}
  \item[Major.] Could materially alter urgent management or diagnostic
  interpretation. Examples include a missed or invented pneumothorax, major
  consolidation or edema, large effusion, acute critical finding, wrong major
  polarity, wrong laterality with management implications, seriously
  malpositioned support device, or reversal of an important temporal change.
  \item[Moderate.] Clinically meaningful but not immediately dangerous; for
  example, omission or invention of a nontrivial abnormality, meaningful
  severity error, incorrect secondary device detail, or loss of important
  uncertainty.
  \item[Minor.] Limited clinical consequence; for example, a small imprecision,
  harmless over-specificity, or omission of a low-importance secondary fact.
  \item[None.] No error. Do not label a real error as none.
\end{description}

\paragraph{Component scores.}
All component scores must be integers. Start from the maximum in each dimension
and reduce the score according to the errors actually present. Use the full
range when warranted; do not cluster all candidates into a narrow band.

\begin{description}
  \item[Clinical factuality (0--40).] Measures whether asserted clinical
  content is supported and noncontradictory, including hallucinations,
  incorrect diagnoses, internal contradictions, and clinically important
  overstatement. Scores 38--40 indicate essentially fully supported content;
  34--37, only minor unsupported or imprecise content; 26--33, at least one
  moderate factual problem; 15--25, one major or several moderate problems; and
  0--14, multiple major errors or a seriously unreliable account.

  \item[Finding coverage (0--25).] Measures recall of reference-supported
  positives, important negatives, devices, and meaningful temporal conclusions.
  Critical facts receive more weight than secondary details, and repetition
  receives no additional credit. Scores 23--25 indicate coverage of all
  critical and nearly all secondary facts; 19--22, all critical facts with only
  minor omissions; 13--18, one meaningful or several secondary omissions;
  6--12, a major or critical omission or broad under-reporting; and 0--5, most
  important reference content missing.

  \item[Negation consistency (0--15).] Measures present, absent, or uncertain
  polarity and preservation of hedging. Scores 14--15 indicate full
  consistency; 11--13, only minor ambiguity; 7--10, one moderate error; 3--6,
  one major or several moderate polarity errors; and 0--2, pervasive or
  dangerous polarity reversal.

  \item[Anatomy/device/temporal accuracy (0--15).] Measures anatomy,
  laterality, distribution, severity or quantity, device identity and position,
  procedures, and interval change. Scores 14--15 indicate accurate attributes;
  11--13, only minor imprecision; 7--10, one moderate error; 3--6, one major or
  several moderate errors; and 0--2, pervasive or dangerous
  location/device/temporal errors.

  \item[Language quality (0--5).] Measures concise, coherent, nonredundant
  professional radiology language. A score of 5 is clear and concise; 4 has a
  minor stylistic issue; 3 has noticeable but readable redundancy or
  awkwardness; 1--2 is substantially confusing; and 0 is unusable. Do not use
  this category to re-penalize a clinical error.
\end{description}

\paragraph{Cross-dimension penalty rule.}
Component dimensions are distinct, but some clinical errors legitimately
affect more than one dimension. For example, ``no pneumothorax'' when
pneumothorax is present affects clinical factuality and negation consistency; a
wrong catheter tip affects clinical factuality and
anatomy/device/temporal accuracy; and omitting the catheter affects finding
coverage and may affect the device dimension. Apply such clinically linked
effects consistently, but do not deduct the same error again from unrelated
dimensions or multiply penalties merely to lower the overall score. List the
underlying error once in the errors array.

\paragraph{Overall calibration.}
The overall score must equal the exact sum of the five components:
90--100 means clinically equivalent to the reference, with at most negligible
or minor wording/detail differences; 75--89 means a useful report with only
minor errors or limited moderate imperfection; 50--74 means a meaningful
clinical omission, unsupported assertion, contradiction, or attribute error
and is not clinically equivalent; 25--49 indicates at least one major error or
several consequential errors; and 0--24 is seriously unreliable or dominated
by major errors.

A major error must have a substantial numerical consequence and normally
precludes a score of 90 or above. A missed or invented critical finding, major
polarity reversal, wrong clinically important laterality, or dangerous device
position should generally keep the overall score at 74 or below. Multiple major
errors should generally keep it below 50. These are calibration safeguards, not
permission to ignore the five component scores.

\paragraph{Blindness and fairness.}
\begin{itemize}
  \item Candidate identifiers A--G are arbitrary. Do not infer model identity,
  quality, or expected ranking from writing style, length, position, or
  metadata.
  \item Score long and short reports by clinical content, not verbosity.
  \item Do not favor a candidate merely because it resembles the reference
  lexically, and do not penalize a concise report that preserves all important
  facts.
  \item Evaluate deterministic duplicate groups identically.
  \item Use low confidence when the reference is ambiguous or internally
  inconsistent.
\end{itemize}

\paragraph{Required output.}
Return only one valid JSON object and no surrounding prose. Include candidates
A--G exactly once. Every substantive error required to justify the component
scores must be reported. If no error exists, return exactly one error entry with
type and severity both set to ``none.'' Error descriptions must identify the
candidate claim and the conflicting or missing reference fact without
introducing information not present in the reference. The rationale must
summarize the candidate's most important strength and error in one concise
sentence. The overall score must equal the exact sum of the five integer
component scores. Ranking is ordered from best to worst, with tied candidates
placed in the same group. No Markdown delimiters or additional text may appear
before or after the JSON object. The required output schema is:

\begin{lstlisting}[style=jsonschema]
{
  "reference_key_facts": [
    {
      "fact": "brief reference-supported fact",
      "importance": "critical|secondary"
    }
  ],
  "candidate_results": [
    {
      "candidate_id": "A",
      "scores": {
        "clinical_factuality": 0,
        "finding_coverage": 0,
        "negation_consistency": 0,
        "anatomy_device_temporal_accuracy": 0,
        "language_quality": 0,
        "overall_score": 0
      },
      "errors": [
        {
          "type": "omission|hallucination|negation_or_polarity|anatomy_or_laterality|severity_or_quantity|temporal_comparison|device_or_procedure|internal_contradiction|unsupported_specificity|redundancy_or_fluency|none",
          "severity": "none|minor|moderate|major",
          "description": "brief evidence-based description"
        }
      ],
      "rationale": "one concise sentence"
    }
  ],
  "ranking": [["A"], ["B", "C"], ["D"], ["E"], ["F"], ["G"]],
  "all_candidates_clinically_equivalent": false,
  "confidence": "high|medium|low",
  "comparative_summary": "one concise sentence"
}
\end{lstlisting}

\bibliography{aaai2027}

%% file: qualitative-examples.tex
\subsection{Case 3: Post-CABG Chest with Fractured Sternotomy Wires}
\label{app:example-c}

\begin{figure}[!htbp]
\centering
\begin{minipage}[t]{0.116\textwidth}
    \centering
    \includegraphics[width=\linewidth,height=0.105\textheight,keepaspectratio]{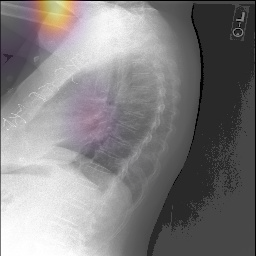}\\[-1pt]
    {\scriptsize PromptMRG}
  \end{minipage}\hfill
\begin{minipage}[t]{0.116\textwidth}
    \centering
    \includegraphics[width=\linewidth,height=0.105\textheight,keepaspectratio]{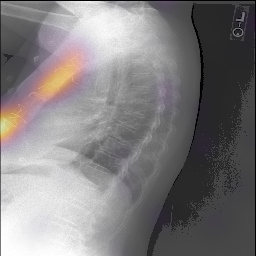}\\[-1pt]
    {\scriptsize Radar}
  \end{minipage}\hfill
\begin{minipage}[t]{0.116\textwidth}
    \centering
    \includegraphics[width=\linewidth,height=0.105\textheight,keepaspectratio]{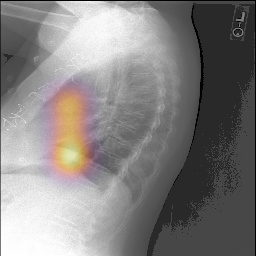}\\[-1pt]
    {\scriptsize RGRG}
  \end{minipage}\hfill
\begin{minipage}[t]{0.116\textwidth}
    \centering
    \includegraphics[width=\linewidth,height=0.105\textheight,keepaspectratio]{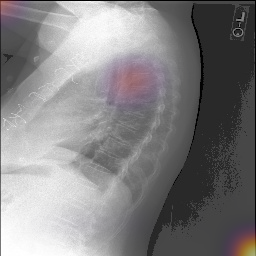}\\[-1pt]
    {\scriptsize CXRMate-ED}
  \end{minipage}\hfill
\begin{minipage}[t]{0.116\textwidth}
    \centering
    \includegraphics[width=\linewidth,height=0.105\textheight,keepaspectratio]{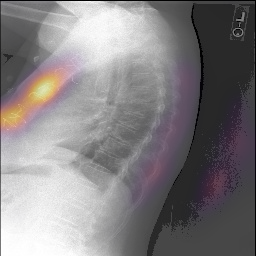}\\[-1pt]
    {\scriptsize PriorRG}
  \end{minipage}\hfill
\begin{minipage}[t]{0.116\textwidth}
    \centering
    \includegraphics[width=\linewidth,height=0.105\textheight,keepaspectratio]{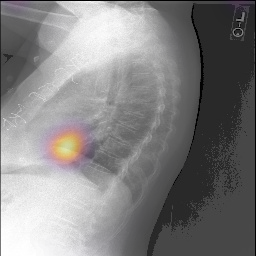}\\[-1pt]
    {\scriptsize MLRG}
  \end{minipage}\hfill
\begin{minipage}[t]{0.116\textwidth}
    \centering
    \includegraphics[width=\linewidth,height=0.105\textheight,keepaspectratio]{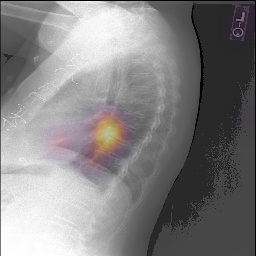}\\[-1pt]
    {\scriptsize No-gaze}
  \end{minipage}\hfill
\begin{minipage}[t]{0.116\textwidth}
    \centering
    \includegraphics[width=\linewidth,height=0.105\textheight,keepaspectratio]{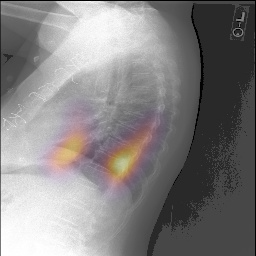}\\[-1pt]
    {\scriptsize \method{} (ours)}
  \end{minipage}
\caption{Qualitative report-and-attention comparison for Case 3. Panels follow
the same method order as Figure~\ref{fig:example-a}.}
\label{fig:example-c}
\end{figure}
\FloatBarrier

\paragraph{Reports.}
\begin{description}
\item[Reference.] \dopaA{Pain status post median sternotomy and CABG.}
\dopaB{Several fractured wires are again seen.}
\dopaC{The cardiac silhouette remains top-normal to mildly enlarged.}
\dopaD{The lungs are clear without focal consolidation.}
\dopaE{No pleural effusion or pneumothorax is seen.}

\item[No-gaze.] AP and lateral views of the chest provided.
\dopaD{There is no focal consolidation}, \dopaE{effusion, or pneumothorax}.
\reporterror{There is mild interstitial pulmonary edema}.
\reporterror{Heart size is normal}. The mediastinal contour is unremarkable.
Imaged osseous structures are intact. No free air below the right
hemidiaphragm is seen. \reporterror{Sternotomy wires appear intact}.

\item[PromptMRG.] \dopaA{the patient is status post median sternotomy and
CABG}. \reporterror{right-sided PICC tip terminates in the mid SVC}.
\dopaC{the heart size is mildly enlarged but unchanged}. the mediastinal and
hilar contours are stable. there is no pulmonary edema. \reporterror{minimal
streaky opacification in the retrocardiac region likely reflects atelectasis}.
\dopaD{no focal consolidation concerning for pneumonia is present}. there are
multilevel degenerative changes in the thoracic spine.

\item[Radar.] PA and lateral views of the chest provided. Midline sternotomy
wires and mediastinal clips are noted. \dopaD{There is no focal
consolidation}, \dopaE{effusion, or pneumothorax}. \reporterror{The
cardiomediastinal silhouette is normal}. Imaged osseous structures are intact.
No free air below the right hemidiaphragm is seen.

\item[RGRG.] \dopaE{There is no pleural effusion or pneumothorax}.
\reporterror{The cardiomediastinal silhouette is normal}.
\reporterror{Moderate cardiomegaly is unchanged}. No acute cardiopulmonary
process. No acute cardiopulmonary abnormality. \reporterror{The
cardiomediastinal silhouette is unremarkable}. There is no evidence of acute
cardiopulmonary process. \dopaE{There is no pneumothorax or pleural effusion}.

\item[CXRMate-ED.] \dopaC{The heart size is mildly enlarged}. The mediastinal
and hilar contours are unchanged. \reporterror{There is mild pulmonary
vascular congestion}. \dopaD{No focal consolidation}, \dopaE{pleural
effusion, or pneumothorax} is seen. \reporterror{Mild pulmonary vascular
congestion}. \dopaD{No focal consolidation}.

\item[PriorRG.] PA and lateral views of the chest provided. Midline sternotomy
wires and mediastinal clips are again noted. \dopaC{The heart is top-normal in
size}. Mediastinal contour is normal. \dopaD{Lungs are clear without focal
consolidation}, \dopaE{large effusion or pneumothorax}. No signs of congestion
or edema. Bony structures are intact. No free air below the right
hemidiaphragm.

\item[MLRG.] pa and lateral views of the chest provided. midline sternotomy
wires and mediastinal clips are again noted. \dopaD{there is no focal
consolidation}, \dopaE{effusion, or pneumothorax}. \reporterror{the
cardiomediastinal silhouette is normal}. imaged osseous structures are intact.
no free air below the right hemidiaphragm is seen.

\item[\method{} (ours).] \dopaA{Patient is status post median sternotomy and
CABG.} \dopaB{Several fractured wires are again seen.} \dopaD{No focal
consolidation is seen.} \dopaE{There is no pleural effusion or pneumothorax.}
\dopaC{The cardiac silhouette is top-normal to mildly enlarged}. Mediastinal
contours are unremarkable.

\textbf{Retrieved knowledge: ``Mild enlargement of the cardiac silhouette.''}
This supports the reference-consistent cardiac-size description. \method{}
also recovers the post-CABG status and fractured-wire finding.
\end{description}

\subsection{Case 4: New Bilateral Lower-lobe Opacities with Pacemaker}
\label{app:example-d}

\begin{figure}[!htbp]
\centering
\begin{minipage}[t]{0.116\textwidth}
    \centering
    \includegraphics[width=\linewidth,height=0.105\textheight,keepaspectratio]{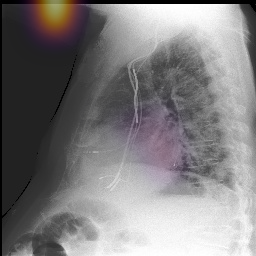}\\[-1pt]
    {\scriptsize PromptMRG}
  \end{minipage}\hfill
\begin{minipage}[t]{0.116\textwidth}
    \centering
    \includegraphics[width=\linewidth,height=0.105\textheight,keepaspectratio]{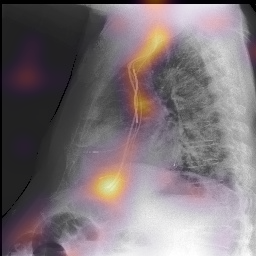}\\[-1pt]
    {\scriptsize Radar}
  \end{minipage}\hfill
\begin{minipage}[t]{0.116\textwidth}
    \centering
    \includegraphics[width=\linewidth,height=0.105\textheight,keepaspectratio]{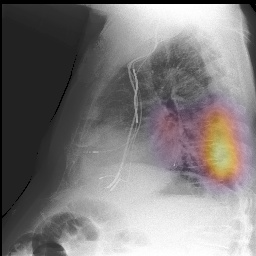}\\[-1pt]
    {\scriptsize RGRG}
  \end{minipage}\hfill
\begin{minipage}[t]{0.116\textwidth}
    \centering
    \includegraphics[width=\linewidth,height=0.105\textheight,keepaspectratio]{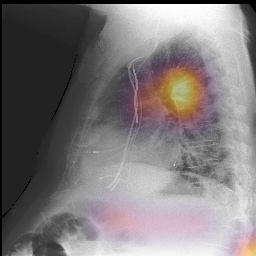}\\[-1pt]
    {\scriptsize CXRMate-ED}
  \end{minipage}\hfill
\begin{minipage}[t]{0.116\textwidth}
    \centering
    \includegraphics[width=\linewidth,height=0.105\textheight,keepaspectratio]{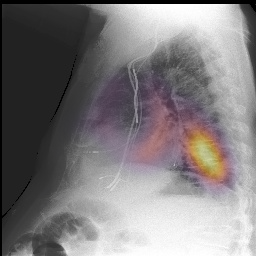}\\[-1pt]
    {\scriptsize PriorRG}
  \end{minipage}\hfill
\begin{minipage}[t]{0.116\textwidth}
    \centering
    \includegraphics[width=\linewidth,height=0.105\textheight,keepaspectratio]{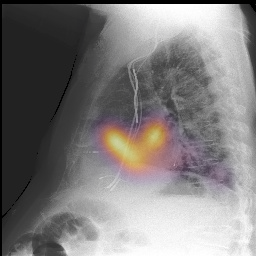}\\[-1pt]
    {\scriptsize MLRG}
  \end{minipage}\hfill
\begin{minipage}[t]{0.116\textwidth}
    \centering
    \includegraphics[width=\linewidth,height=0.105\textheight,keepaspectratio]{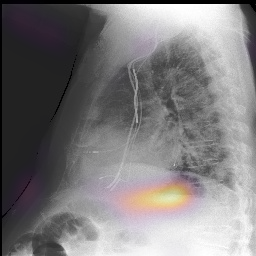}\\[-1pt]
    {\scriptsize No-gaze}
  \end{minipage}\hfill
\begin{minipage}[t]{0.116\textwidth}
    \centering
    \includegraphics[width=\linewidth,height=0.105\textheight,keepaspectratio]{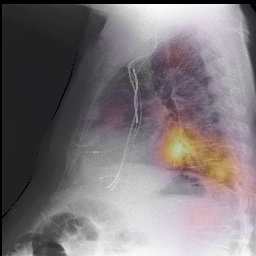}\\[-1pt]
    {\scriptsize \method{} (ours)}
  \end{minipage}
\caption{Qualitative report-and-attention comparison for Case 4. Panels follow
the same method order as Figure~\ref{fig:example-a}.}
\label{fig:example-d}
\end{figure}
\FloatBarrier

\paragraph{Reports.}
\begin{description}
\item[Reference.] \dopaA{The lungs are well expanded and show a new right and
left lower lobe opacity.} \dopaB{The cardiac silhouette is enlarged,
unchanged.} \dopaC{The mediastinal silhouette and hilar contours are
unremarkable.} \dopaD{No pleural effusion or pneumothorax is present.}
\dopaE{Multiple right ventricular and right atrium leads are noted,
unchanged.} \dopaF{A left-sided pacer is also unchanged in position.}

\item[No-gaze.] AP and lateral chest radiographs were obtained.
\reporterror{Widespread interstitial opacities are new since \_\_\_.}
Compared to the prior study, \reporterror{cephalization of pulmonary
vasculature has progressed}. \dopaA{Heterogeneous opacity in the right lower
lobe is also present}. \dopaD{There is no pneumothorax or pleural effusion}.
\reporterror{A left chest wall catheter tip terminates in the lower SVC}.

\item[PromptMRG.] pa and lateral views of the chest provided. \dopaF{left
chest wall aicd is again noted} with \dopaE{leads extending to the region the
right atrium and right ventricle}. \dopaB{the heart remains moderately
enlarged}. \reporterror{there is no focal consolidation concerning for
pneumonia}. \reporterror{there is mild left basal atelectasis}. no overt
edema. \dopaC{mediastinal contour is stable} with unfolded thoracic aorta.
bony structures are intact.

\item[Radar.] PA and lateral chest radiographs were obtained. \dopaA{The lungs
are well expanded}. \reporterror{There is no focal consolidation}, \dopaD{effusion,
or pneumothorax}. \reporterror{Cardiac and mediastinal contours are normal}.
\dopaE{Dual-chamber pacemaker leads terminate in the right atrium and right
ventricle}. Surgical clips are noted in the upper abdomen.

\item[RGRG.] \dopaD{There is no pneumothorax or pleural effusion}.
\reporterror{The cardiomediastinal silhouette is unremarkable}.
\dopaC{The mediastinal and hilar contours are unremarkable}.
\reporterror{The cardiomediastinal silhouette is normal}.
\reporterror{Cardiomediastinal silhouette is normal}.

\item[CXRMate-ED.] \dopaF{Left-sided AICD device is noted} with
\dopaE{leads extending to the region of the right atrium and right ventricle}.
\reporterror{Lung volumes are slightly decreased}. \dopaB{The heart remains
moderately enlarged}. \dopaC{The mediastinal contours are stable}. There is
\reporterror{mild pulmonary edema}. \dopaD{No large pleural effusion or
pneumothorax is seen}. \reporterror{Mild pulmonary edema}.

\item[PriorRG.] \reporterror{The lungs are low in volume} and
\dopaA{show a right lower lobe opacity}. \dopaB{The cardiac silhouette is
enlarged}. \dopaC{The mediastinal silhouette and hilar contours are normal}.
\dopaD{No pleural effusion or pneumothorax is present}. \dopaF{A left-sided
pacer} terminates with its \dopaE{leads in the right atrium and right
ventricle appropriately}.

\item[MLRG.] frontal and lateral views of the chest demonstrate a
\dopaF{left pectoral cardiac pacer / aicd} with \dopaE{leads terminating in
the right atrium and right ventricle}. \reporterror{massive} \dopaB{enlargement
of the cardiac silhouette is unchanged}. \dopaC{the mediastinal and hilar
contours are within normal limits}. the lungs are relatively well aerated.
\reporterror{there is mild perihilar vascular congestion without frank edema}.
\dopaD{there is no large effusion or pneumothorax}.

\item[\method{} (ours).] \dopaA{The lungs are well expanded}. There are
\reporterror{diffusely increased interstitial markings}, with a \dopaA{more
focal patchy opacity at the right lower lobe}. \dopaB{The cardiac silhouette
is enlarged}. \dopaC{The mediastinal silhouette and hilar contours are
normal}. \dopaD{No pleural effusion or pneumothorax is present}. \dopaF{A
left-sided pacer} terminates with its \dopaE{leads in the right atrium and
right ventricle}.

\textbf{Retrieved knowledge:} the retrieved context identifies
cardiomegaly, a left-sided pacemaker with right-atrium/right-ventricle leads,
and a focal right lower-lobe airspace opacity. This directly supports the
device and cardiac findings and supports the lower-lobe opacity finding.
\end{description}